\pdfoutput=1
\documentclass[10pt,twocolumn,letterpaper]{article}
\usepackage[pagenumbers]{cvpr}

\usepackage{bm,multirow,algorithm,algpseudocode,tikz}
\usetikzlibrary{arrows.meta,positioning,calc,fit}
\newcommand{\method}{TRACER}
\newcommand{\methodfull}{Temporal Response-Aware Calibration for Error Reduction}
\newcommand{\NA}{\textemdash}
\newcommand{\fp}{\mathrm{fp}}
\newcommand{\qt}{\mathrm{q}}
\newcommand{\norm}[1]{\left\lVert #1\right\rVert}
\newcommand{\R}{\mathbb{R}}
\newcommand{\diag}{\operatorname{diag}}
\newcommand{\clip}{\operatorname{clip}}
\usepackage{pgfplots}
\pgfplotsset{compat=1.18}

\usepackage{colortbl,tabularx}
\usepackage{needspace}
\definecolor{modelshade}{RGB}{235,235,237}
\definecolor{methodshade}{RGB}{244,242,253}
\newcommand{\modelband}[2]{\rowcolor{modelshade}\multicolumn{#1}{c}{\strut #2}\\}
\newcommand{\hyworldsetting}{\textbf{HY-World 1.5} ($\sim\!14$\,s, $1280\!\times\!704$, 16\,fps)}
\newcommand{\lingbotsmallsetting}{\textbf{LingBot-World 2.0 1.3B} ($\sim\!10$\,s, $832\!\times\!480$, 16\,fps)}
\newcommand{\lingbotlargesetting}{\textbf{LingBot-World 2.0 14B} ($\sim\!15$\,s, $832\!\times\!480$, 16\,fps)}
\newcommand{\matrixgamesetting}{\textbf{Matrix-Game 2.0} ($\sim\!10$\,s, $640\!\times\!352$, 16\,fps)}

\usepackage{etoolbox}
\AtBeginEnvironment{equation}{\small}
\AtBeginEnvironment{equation*}{\small}
\AtBeginEnvironment{align}{\small}
\AtBeginEnvironment{align*}{\small}

\definecolor{cvprblue}{rgb}{0.21,0.49,0.74}
\usepackage[pagebackref,breaklinks,colorlinks,allcolors=cvprblue]{hyperref}
\hypersetup{
  pdftitle={\method: \methodfull{} in Quantized Causal World Models},
  pdfauthor={Yufeng Yuan, Shuaiting Li, Jiahao Wang, Jingye Chen, Qiuyu Wang, Hao Ouyang, Yujun Shen, Haibin Shen, Yao Yao}
}

\title{\method: \methodfull{} in Quantized Causal World Models}
\author{%
  Yufeng Yuan$^{1,3,*}$ \quad Shuaiting Li$^{2,3,*}$ \quad
  Jiahao Wang$^{1,3}$ \quad Jingye Chen$^{3}$\\[1pt]
  Qiuyu Wang$^{3}$ \quad Hao Ouyang$^{3}$ \quad Yujun Shen$^{3}$ \quad
  Haibin Shen$^{2}$ \quad Yao Yao$^{1,\dagger}$\\[3pt]
  {\normalsize $^{1}$Nanjing University \qquad $^{2}$Zhejiang University \qquad $^{3}$Ant Group}\\[1pt]
  {\small $^{*}$Equal contribution. \qquad $^{\dagger}$Corresponding author.}%
}
\date{}

\usetikzlibrary{svg.path}
\newcommand{\trProjectIcon}{%
  \tikz[x=1pt,y=1pt,yscale=-1,sharp corners]{%
    \definecolor{trBlue}{HTML}{2652DB}
    \definecolor{trPurple}{HTML}{6234CD}
    \shade[top color=trBlue,bottom color=trPurple,shading angle=45,
           rounded corners=5.2pt] (0,0) rectangle (24,24);
    \fill[white] svg {M5.2 5.4 H20.6 L19.35 9.6 H14.35 L11.1 18.9 H6.2 L9.45 9.6 H3.85 Z};
    \draw[trBlue!50!trPurple,line width=1.1pt] (3.8,16) -- (18.6,11.2);}}
\newcommand{\trGitHubIcon}{%
  \tikz[x=1pt,y=1pt,yscale=-1,sharp corners]{%
    \path[use as bounding box] (0,0) rectangle (24,24);
    \definecolor{trGitInk}{HTML}{1C2330}
    \fill[trGitInk] svg {
      M 12 .297 c -6.63 0 -12 5.373 -12 12 0 5.303 3.438 9.8 8.205 11.385 .6 .113 .82 -.258 .82 -.577 0 -.285
      -.01 -1.04 -.015 -2.04 -3.338 .724 -4.042 -1.61 -4.042 -1.61 C 4.422 18.07 3.633 17.7 3.633 17.7 c -1.087
      -.744 .084 -.729 .084 -.729 1.205 .084 1.838 1.236 1.838 1.236 1.07 1.835 2.809 1.305 3.495 .998 .108 -.776
      .417 -1.305 .76 -1.605 -2.665 -.3 -5.466 -1.332 -5.466 -5.93 0 -1.31 .465 -2.38 1.235 -3.22 -.135 -.303
      -.54 -1.523 .105 -3.176 0 0 1.005 -.322 3.3 1.23 .96 -.267 1.98 -.399 3 -.405 1.02 .006 2.04 .138 3 .405
      2.28 -1.552 3.285 -1.23 3.285 -1.23 .645 1.653 .24 2.873 .12 3.176 .765 .84 1.23 1.91 1.23 3.22 0 4.61
      -2.805 5.625 -5.475 5.92 .42 .36 .81 1.096 .81 2.22 0 1.606 -.015 2.896 -.015 3.286 0 .315 .21 .69 .825 .57
      C 20.565 22.092 24 17.592 24 12.297 c 0 -6.627 -5.373 -12 -12 -12};}}
\newcommand{\trHFIcon}{%
  \tikz[x=1pt,y=1pt,yscale=-1,sharp corners]{%
    \path[use as bounding box] (0,0) rectangle (95,88);
    \definecolor{trYellow}{HTML}{FFD21E}
    \definecolor{trOrange}{HTML}{FF9D0B}
    \definecolor{trDark}{HTML}{3A3B45}
    \definecolor{trRed}{HTML}{FF323D}
    \fill[trOrange] (47.21,41.75) circle[radius=38.75pt];
    \fill[trYellow] (47.21,41.75) circle[radius=34.75pt];
    \fill[trOrange] (24.21,33.75) circle[radius=3.25pt] (70.71,33.75) circle[radius=3.25pt];
    \fill[trDark] svg {
      M 58.5 32.3 C 59.78 32.74 60.28 35.36 61.57 34.68 C 64.01 33.38 64.94 30.36 63.64 27.92 C 62.35 25.48 59.32
      24.55 56.88 25.85 C 54.44 27.14 53.51 30.17 54.81 32.61 C 55.42 33.76 57.36 31.89 58.51 32.29 L 58.5 32.3 Z
      M 34.95 32.3 C 33.67 32.74 33.16 35.36 31.88 34.68 C 29.44 33.38 28.51 30.36 29.81 27.92 C 31.1 25.48 34.13
      24.55 36.57 25.85 C 39.01 27.14 39.94 30.17 38.64 32.61 C 38.03 33.76 36.08 31.89 34.94 32.29 L 34.95 32.3
      Z};
    \fill[trRed] svg {
      M 46.96 56.29 C 56.79 56.29 59.96 47.53 59.96 43.03 C 59.96 40.69 58.39 41.43 55.87 42.67 C 53.54 43.82
      50.41 45.41 46.97 45.41 C 39.78 45.41 33.97 38.53 33.97 43.03 C 33.97 47.53 37.13 56.29 46.97 56.29 H 46.96
      Z};
    \fill[trDark,even odd rule] svg {
      M 39.43 54 C 40.5 51.83 42.42 50.21 44.73 49.51 C 45.13 49.39 45.54 50.08 45.97 50.79 C 46.37 51.47 46.79
      52.16 47.21 52.16 C 47.66 52.16 48.11 51.48 48.54 50.81 C 48.99 50.11 49.43 49.43 49.86 49.56 C 52.01 50.24
      53.8 51.74 54.86 53.73 C 58.59 50.79 59.96 45.99 59.96 43.03 C 59.96 40.69 58.39 41.43 55.87 42.67 L 55.73
      42.74 C 53.42 43.89 50.34 45.41 46.96 45.41 C 43.58 45.41 40.51 43.89 38.19 42.74 C 35.59 41.45 33.96 40.64
      33.96 43.03 C 33.96 46.08 35.42 51.09 39.43 54 H 39.43 Z};
    \foreach \mirror in {1,-1} {%
      \begin{scope}[shift={(47.46,0)},xscale=\mirror,shift={(-47.46,0)}]
        \fill[trOrange] svg {
          M 17.52 48 C 15.9 48 14.46 48.66 13.45 49.87 C 12.59 50.93 12.12 52.26 12.12 53.63 C 11.49 53.44 10.84
          53.34 10.18 53.33 C 8.63 53.33 7.23 53.92 6.24 54.99 C 4.42 56.88 4.1 59.74 5.44 61.99 C 4.55 62.71 3.93
          63.7 3.65 64.81 C 3.41 65.71 3.17 67.61 4.45 69.55 C 3.47 71.05 3.34 72.94 4.08 74.57 C 5.1 76.89 7.65
          78.71 12.6 80.67 C 15.67 81.89 18.49 82.67 18.51 82.68 C 22.07 83.67 25.74 84.2 29.44 84.28 C 35.3 84.28
          39.49 82.48 41.9 78.94 C 45.78 73.25 45.23 68.04 40.2 63.02 C 37.43 60.24 35.58 56.15 35.2 55.25 C 34.42
          52.59 32.36 49.63 28.95 49.63 C 27.11 49.66 25.4 50.58 24.35 52.09 C 23.35 50.83 22.37 49.84 21.49 49.27 C
          20.32 48.48 18.94 48.03 17.52 48 Z M 17.52 52 C 18.03 52 18.66 52.22 19.34 52.65 C 21.48 54.01 25.59 61.08
          27.1 63.83 C 27.6 64.75 28.47 65.14 29.24 65.14 C 30.79 65.14 31.99 63.61 29.39 61.66 C 25.47 58.73 26.84
          53.94 28.71 53.65 C 28.79 53.63 28.88 53.63 28.95 53.63 C 30.65 53.63 31.4 56.56 31.4 56.56 C 31.4 56.56
          33.6 62.08 37.38 65.86 C 41.15 69.63 41.35 72.66 38.6 76.69 C 36.72 79.44 33.13 80.27 29.44 80.27 C 25.63
          80.27 21.71 79.37 19.52 78.81 C 19.41 78.78 6.07 75.01 7.76 71.81 C 8.04 71.27 8.51 71.05 9.1 71.05 C 11.48
          71.05 15.8 74.59 17.67 74.59 C 18.08 74.59 18.37 74.42 18.5 73.99 C 19.29 71.14 6.44 69.94 7.52 65.82 C
          7.72 65.09 8.23 64.8 8.96 64.8 C 12.1 64.8 19.16 70.33 20.64 70.33 C 20.75 70.33 20.84 70.3 20.88 70.23 C
          21.62 69.03 21.21 68.19 15.98 65.03 C 10.77 61.87 7.1 59.97 9.18 57.7 C 9.42 57.44 9.76 57.32 10.18 57.32 C
          13.35 57.32 20.84 64.14 20.84 64.14 C 20.84 64.14 22.86 66.24 24.09 66.24 C 24.37 66.24 24.61 66.14 24.77
          65.86 C 25.63 64.4 16.71 57.64 16.21 54.85 C 15.87 52.95 16.45 52 17.52 52 L 17.52 52 Z};
        \fill[trYellow] svg {
          M 38.6 76.69 C 41.35 72.65 41.15 69.62 37.38 65.85 C 33.6 62.08 31.4 56.55 31.4 56.55 C 31.4 56.55 30.58
          53.35 28.71 53.65 C 26.84 53.95 25.47 58.73 29.39 61.66 C 33.3 64.59 28.61 66.58 27.1 63.83 C 25.6 61.08
          21.48 54.01 19.34 52.65 C 17.21 51.3 15.71 52.05 16.21 54.85 C 16.71 57.64 25.64 64.4 24.77 65.85 C 23.9
          67.32 20.84 64.14 20.84 64.14 C 20.84 64.14 11.27 55.43 9.18 57.7 C 7.1 59.97 10.77 61.87 15.98 65.03 C
          21.21 68.19 21.62 69.03 20.88 70.23 C 20.13 71.43 8.6 61.7 7.52 65.83 C 6.44 69.94 19.29 71.13 18.5 73.98 C
          17.7 76.83 9.44 68.6 7.76 71.8 C 6.06 75.01 19.41 78.78 19.52 78.81 C 23.82 79.93 34.77 82.3 38.6 76.69 Z};
      \end{scope}}}}

\definecolor{trLinkInk}{HTML}{20283B}
\definecolor{trLinkEdge}{HTML}{CBD3E3}
\definecolor{trLinkPaper}{HTML}{F7F9FD}
\newcommand{\trLink}[4]{%
  \href{#1}{%
    \tikz\node[draw=trLinkEdge,fill=trLinkPaper,text=trLinkInk,
      line width=.48pt,rounded corners=7.2pt,minimum height=14.4pt,
      inner xsep=8.5pt,inner ysep=0pt,outer sep=0pt,
      font=\sffamily\bfseries\fontsize{8.5}{10}\selectfont,
      text height=5.65pt,text depth=.45pt] {%
      \raisebox{\dimexpr 2.60pt-#3/2\relax}{\resizebox{!}{#3}{#2}}%
      \hspace{3.5pt}#4};}}
\newcommand{\trResourceRow}{%
  \trLink{https://robbyant-research.github.io/TRACER/}{\trProjectIcon}{9.1pt}{Project Page}%
  \hspace{9pt}%
  \trLink{https://github.com/robbyant-research/TRACER}{\trGitHubIcon}{9.25pt}{GitHub}%
  \hspace{9pt}%
  \trLink{https://huggingface.co/Robbyant-Research/TRACER}{\trHFIcon}{10pt}{Hugging Face}}

\newsavebox{\trFigure}
\newcommand{\trLinkedTeaser}[1]{%
  \sbox{\trFigure}{#1}%
  \makebox[0pt][l]{%
    \raisebox{\dimexpr\ht\trFigure-6.1pt\relax}[0pt][0pt]{%
      \makebox[\linewidth][c]{\trResourceRow}}}%
  \raisebox{-7pt}[\ht\trFigure][\dp\trFigure]{\usebox{\trFigure}}}

\makeatletter
\renewcommand{\@maketitle}{%
  \newpage
  \vspace*{19.706pt}%
  \begingroup
    \centering
    {\Large\bfseries \@title\par}
    \vspace{10pt}
    {\large\begin{tabular}{@{}c@{}}\@author\end{tabular}\par}
    \vspace{10pt}
  \endgroup
  \noindent\begin{minipage}{\textwidth}
\centering
\trLinkedTeaser{\includegraphics[width=\linewidth]{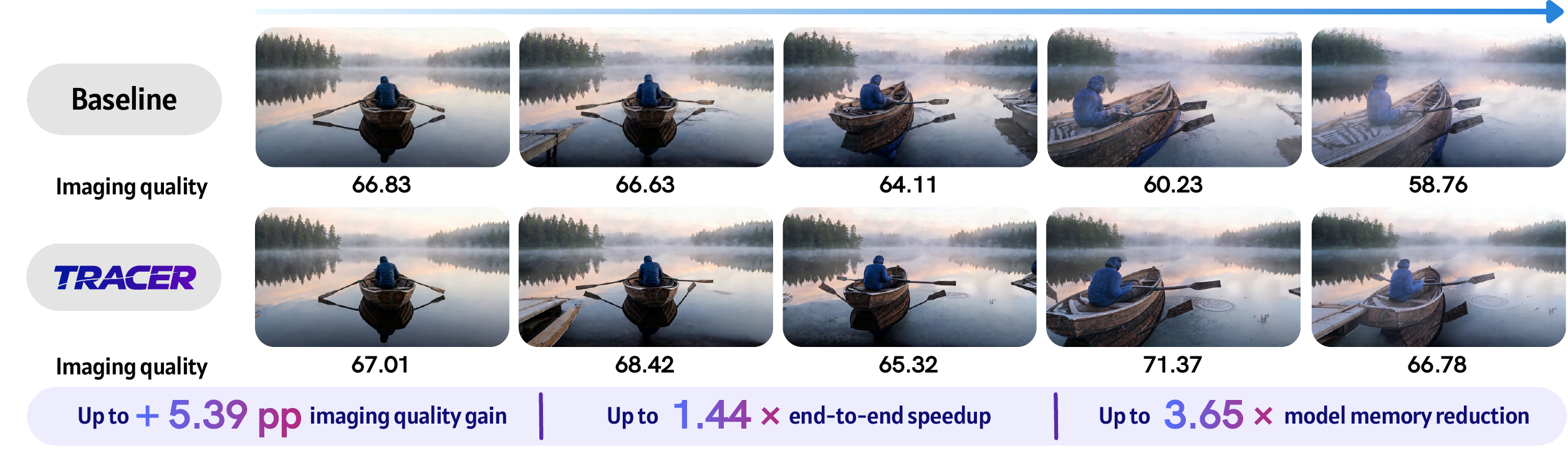}}
\captionsetup{hypcap=false}
\captionof{figure}{\textbf{Visual-quality recovery and efficiency gains with \method{}.} Compared to the quantized baseline whose imaging quality rapidly degrades over time, \method{} sustains high visual detail and temporal stability throughout the rollout, boosting overall imaging quality by up to $5.39$ points while achieving up to $1.44\times$ end-to-end speedup and $3.65\times$ model memory reduction.}
\label{fig:teaser}
\end{minipage}
\par\vspace{16pt}
}
\makeatother

\begin{document}
\maketitle
\begin{abstract}
Causal world models enable interactive video generation under camera and action control, yet their Diffusion Transformer (DiT) backbones incur prohibitive memory footprints and strict latency bottlenecks. While weight--activation quantization effectively alleviates both costs in bi-directional video diffusion models, directly applying it to causal world models causes severe visual degradation over long-horizon rollouts. We trace this temporal drift to causal context propagation: key/value (K/V) projections commit each video chunk into the KV cache once, which is then repeatedly queried by subsequent chunks across multiple denoising steps while continuous latent rollouts progressively compound errors forward. Relying on local, chunk-independent reconstruction objectives, standard quantizers and uniform low-rank compensation overlook this cross-chunk propagation structure, reconstructing all channels equally. To address this, we propose \textbf{\method{}} (\textbf{T}emporal \textbf{R}esponse-\textbf{A}ware \textbf{C}alibration for \textbf{E}rror \textbf{R}eduction), a post-quantization K/V calibration method guided by \textit{causal attention sensitivity}. Specifically, \method{} quantifies how strongly future chunks' attention outputs respond to perturbations in each cached channel, leveraging this sensitivity to allocate a finite low-rank budget toward the most impactful error directions. Guided by \textit{causal attention sensitivity}, the low-rank correction branch is calibrated in closed form against full-precision targets on self-generated quantized trajectories via two-pass recollection. Experiments across four world models and four quantizers show that \method{} consistently improves visual quality and visual plausibility. Under W4A8, \method{} reduces end-to-end latency by up to 30.7\% and peak memory by 59.0\% over BF16.
\end{abstract}
\vspace{-4mm}
\section{Introduction}
\label{sec:intro}

\begin{figure*}[t]
\centering
\includegraphics[width=\linewidth]{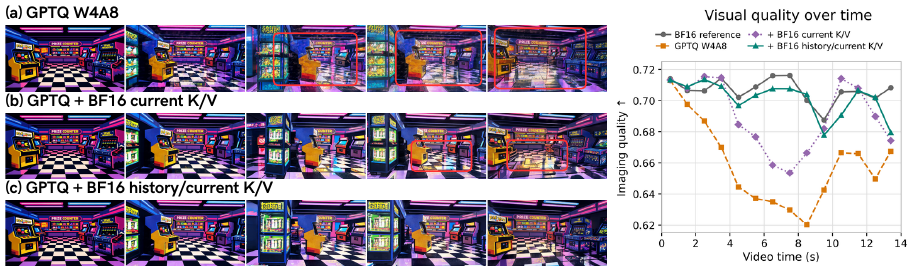}
\caption{\textbf{Diagnostic of K/V quantization errors on a 14\,s HY-World 1.5 rollout.} \textbf{(a)} GPTQ W4A8 degrades rapidly, causing geometric distortion and texture smearing (red boxes). \textbf{(b)} Restoring BF16 K/V only during current-chunk denoising delays early decay but still suffers a quality drop at 4--9\,s as subsequent chunks query quantized KV-cache entries. \textbf{(c)} Restoring BF16 K/V in both KV-cache construction and current-chunk denoising closely tracks the BF16 reference while keeping Q, O, and FFN in W4A8.}
\label{fig:intro-motivation}
\end{figure*}

Causal world models enable interactive video generation under real-time camera and action control~\cite{hyworld2025,worldplay2025,gao2026infinite,he2025matrix}, holding great promise for embodied AI and controllable simulation. Deploying these models, however, faces a dual system challenge: responsive interaction demands low latency, while their massive Diffusion Transformer (DiT) backbones incur prohibitive memory footprints. Weight--activation quantization offers a compelling way to alleviate both costs simultaneously. Yet, while existing quantization methods~\cite{li2026dvd, li2024svdquant, li2026dsaquant} have achieved strong results in bi-directional video diffusion models, directly applying them to causal world models leads to severe, progressive visual degradation over long-horizon rollouts. Restoring long-horizon generation fidelity while preserving quantized efficiency is therefore critical.

Unlike bidirectional generators that denoise a clip jointly, causal models synthesize video sequentially: self-attention key--value (K/V) projections write each chunk into a KV cache once, and subsequent chunks repeatedly attend to them across denoising steps while continuous latent rollouts carry errors forward without resets. Quantization perturbs the K/V projections that write and read cached states even when cache storage stays in BF16. Figure~\ref{fig:intro-motivation} isolates how both pathways compound over a rollout. Direct GPTQ W4A8 (Figure~\ref{fig:intro-motivation}(a)) renders sharp initial frames, but visual quality drops rapidly over time, warping cabinet geometry and smearing floor reflections. Restoring BF16 K/V projections only during current-chunk denoising (Figure~\ref{fig:intro-motivation}(b)) matches two-phase restoration before generated history is read and delays early decay, yet still incurs a pronounced mid-rollout dip and late floor artifacts as subsequent chunks query quantized KV cache entries. Also restoring BF16 K/V during KV cache construction (Figure~\ref{fig:intro-motivation}(c)) removes this mid-rollout collapse and closely tracks the BF16 reference throughout, even with query, output, and feed-forward layers kept at W4A8.

While Figure~\ref{fig:intro-motivation}(c) pinpoints K/V projections as the bottleneck, leaving full K/V layers in BF16 across every DiT block forfeits substantial memory and low-bit compute savings, whereas retraining quantizers over multi-chunk rollouts is costly and quantizer-specific. Post-quantization error compensation~\cite{fu2025quantization, yao2024exploring} resolves this tension in a plug-and-play manner by keeping quantized layers frozen for low-bit execution and recovering lost fidelity through an auxiliary low-rank branch, keeping memory and latency overhead negligible. Existing low-rank compensators, however, optimize local reconstruction isotropically across output channels, treating all cached channels equally even though future chunks query them highly unevenly and thus waste limited rank capacity.


To address this problem, we propose \method{} (\methodfull), a post-quantization K/V calibration framework centered on \emph{causal attention sensitivity}. \method{} analytically evaluates the first-order sensitivity of subsequent chunks' attention outputs with respect to each cached K/V channel at fixed queries: aggregating squared partial derivatives across causal reads captures attention-weight scaling for values as well as query-coordinate and value-residual modulation for keys. To account for realistic rollout drift, the calibration process records K/V inputs and causal attention statistics along self-generated, iteratively refreshed quantized trajectories. Guided by the resulting regularized sensitivity weights, \method{} solves for closed-form ridge residuals against local BF16 K/V targets and compresses them into optimal rank-$r$ factors via joint input- and sensitivity-weighted SVD.

Our contributions are summarized as follows:
\begin{itemize}
 \item We pinpoint K/V projections across KV cache construction and denoising as a key bottleneck in quantized causal world models, and propose \emph{causal attention sensitivity} to prioritize downstream-critical error directions for low-rank K/V compensation.
 \item We present \method{}, a gradient-free, closed-form K/V calibration framework that couples regularized sensitivity weighting with rollout-based SVD residual compression while keeping base quantizers and runtime cache precision intact.
 \item Across four causal world models and four quantizers, \method{} raises W3A8 imaging quality by 2.43 points on average (up to 5.39; +3.22 tail); with W4A8 GPTQ, it cuts latency by 4.77\%--17.05\% (and 5.8\%--38.6\% further with async VAE) and peak memory by 13.58\%--58.98\% vs.\ BF16 at $\leq\!2.95\%$ latency and $\leq\!0.05$\,GiB overhead over GPTQ, enabling 14B in 48\,GiB.
\end{itemize}

\begin{figure*}[!t]
\centering
\includegraphics[width=\textwidth]{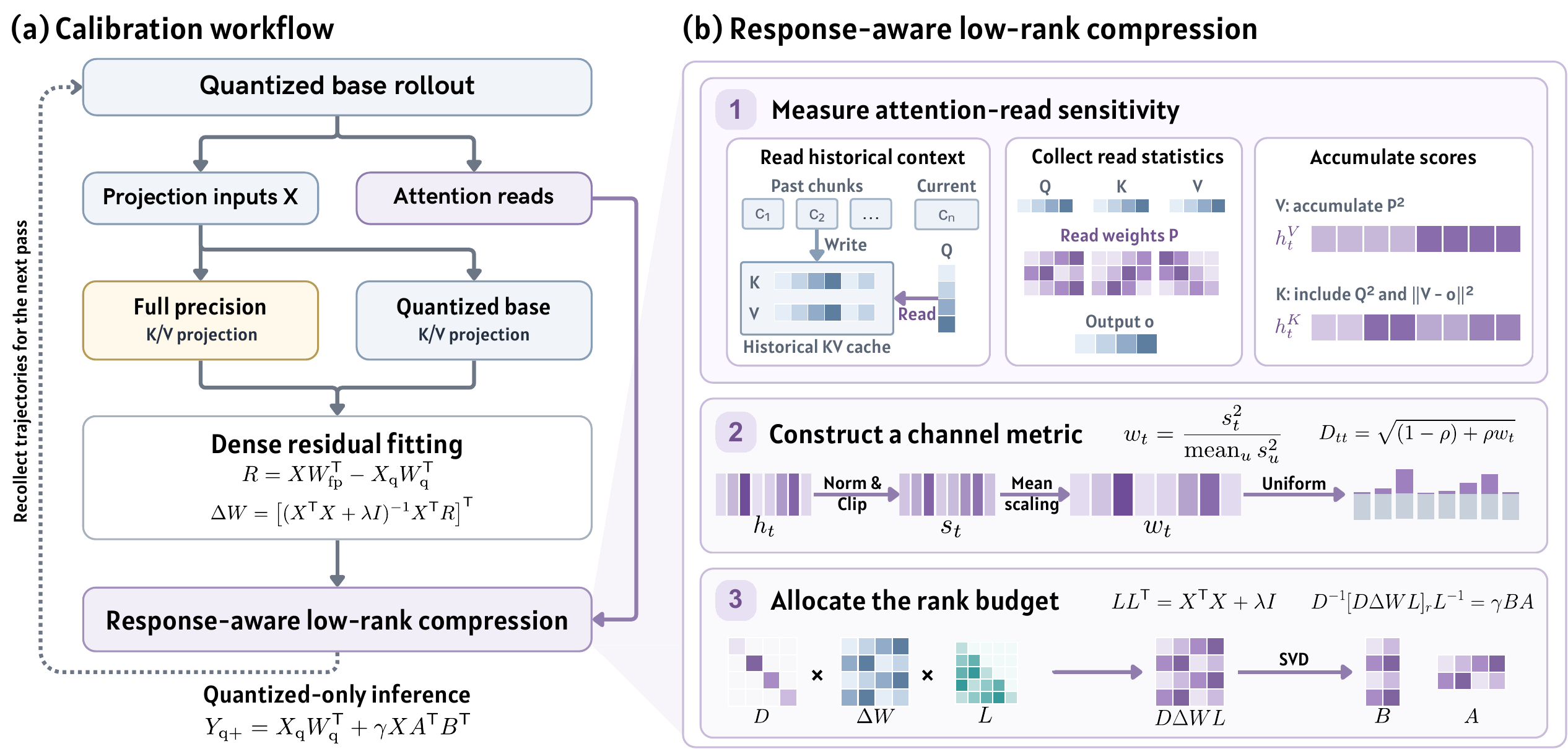}
\caption{\textbf{Overview of \method{}.} \textbf{(a) Calibration workflow:} K/V residuals are fitted to full-precision targets on self-generated quantized rollouts, with trajectories recollected between passes before quantized-only deployment. \textbf{(b) Response-aware low-rank compression:} The dense correction $\Delta W$ is compressed into low-rank factors by \textbf{(1)} measuring causal attention-read sensitivity, \textbf{(2)} constructing a regularized channel metric $D$, and \textbf{(3)} performing weighted SVD with input Cholesky factor $L$. Matrix patterns and weights are schematic.}
\label{fig:overview}
\end{figure*}
\section{Related Work}
\label{sec:related-work}
\subsection{Causal Video Generation}
\label{sec:causal-generation}
Recent work has increasingly framed video synthesis as causal sequence modeling. Diffusion Forcing~\cite{chen2024diffusion} unifies causal prediction with per-token diffusion, while CausVid~\cite{yin2025slow} distills bidirectional diffusion models into few-step autoregressive generators supported by KV caching. To bridge the training--inference gap, Self Forcing~\cite{huang2026self} trains directly on self-generated rollouts. More broadly, action-conditioned video generation enables interactive world simulation~\cite{deepmind2024genie2,parkerholder2025genie3}. Recent systems extend this capability to diverse environments and sustained camera- or action-controlled rollouts~\cite{team2026advancing,hyworld2025,worldplay2025,gao2026infinite,he2025matrix}. Our work investigates the quantization of these models, with a particular focus on preserving their historical conditioning.


To evaluate these capabilities, WBench~\cite{ying2026wbench} benchmarks visual quality, spatial consistency, and interactive behavior, integrating core video-quality metrics from VBench~\cite{huang2024vbench}. We assess visual fidelity and consistency, with navigation as an additional measure.

\subsection{Diffusion Transformer Quantization }
\label{sec:quantization-background}
Post-training quantization for diffusion transformers addresses pronounced channel outliers and timestep variations across image backbones such as PTQ4DiT~\cite{wu2024ptq4dit}, Q-DiT~\cite{chen2025q}, and SVDQuant~\cite{li2024svdquant}, and extends to video generation through temporal distillation in Q-VDiT~\cite{feng2025q}, rotation-based scaling in DVD-Quant~\cite{li2026dvd}, and quantization-aware training in DSAQuant~\cite{li2026dsaquant}. For autoregressive video generation, Quant VideoGen~\cite{xi2026quant} orthogonally compresses KV cache storage.

Lightweight error compensation recovers quantized fidelity without altering the base quantizer, ranging from linear output affine corrections in QwT~\cite{fu2025quantization} to low-rank residual approximations~\cite{hu2021lora}. Specifically, LoRC~\cite{yao2024exploring} factors static weight errors directly, while QERA~\cite{zhang2025qera} weights weight-error reconstruction using input second moments. However, existing low-rank compensators treat output channels isotropically and fit static weight errors rather than rollout-shifted K/V projections.

\section{Method}
\label{sec:method}
\label{sec:history-hypothesis}

\method{} uses \emph{causal attention sensitivity} to guide low-rank K/V error compensation. At fixed queries, this metric characterizes how local perturbations in historical K/V representations affect attention outputs in subsequent chunks. As shown in Figure~\ref{fig:overview}, calibration fits projection residuals against full-precision targets along quantized rollouts, then uses this sensitivity to compress the residuals into low-rank factors. The corrected projections serve both current-chunk denoising and KV cache construction, leaving the quantized backbone and cache storage precision unchanged.

\subsection{Causal Generation Process}
Within a single head under causal attention, a query $q_i$ reads information from visible keys $k_j$ and values $v_j$:
\begin{equation}
 p_{ij}=\frac{\exp(\beta q_i^{\mathsf T}k_j)}
 {\sum_{l\in\mathcal A_i}\exp(\beta q_i^{\mathsf T}k_l)},\qquad
 o_i=\sum_{j\in\mathcal A_i}p_{ij}v_j,
\label{eq:attention}
\end{equation}
where $\beta=d^{-1/2}$, $d$ is the head dimension, and $\mathcal A_i$ denotes the range permitted by the causal mask. Thus, given an initial image $I$ and an action sequence $a_{1:C}$, a causal world model generates latent chunks $z_{1:C}$ as
\begin{equation}
 p_\theta(z_{1:C}\mid I,a_{1:C})
 =\prod_{c=1}^{C}p_\theta(z_c\mid z_{<c},I,a_{\leq c}),
\label{eq:factorization}
\end{equation}
where each chunk $z_c$ is sampled through iterative denoising. Previously generated chunks $z_{<c}$ provide \emph{historical conditioning} through stored key--value representations, referred to as the \emph{KV cache}.

\begin{figure}[!t]
\centering
\includegraphics[width=\linewidth]{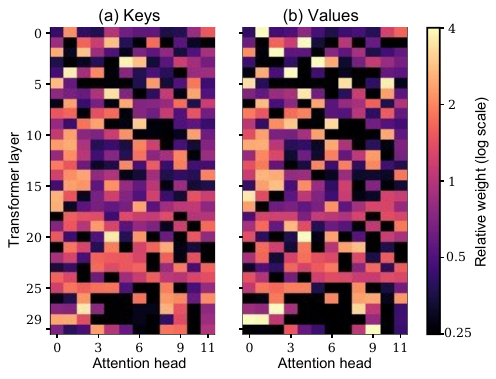}
\caption{\textbf{Causal attention sensitivity on LingBot-World 2.0 1.3B (GPTQ W4A8).} Cells show head-mean scales $s_t$ before uniform mixing, using a shared logarithmic color scale.}
\label{fig:read-sensitivity-heatmap}
\end{figure}

\subsection{Causal Attention Sensitivity}
\label{sec:sensitivity}
To quantify the local influence of each cached channel on downstream attention, we analyze the sensitivity of attention outputs with respect to key-value cache entries. For a historical token $j\in\mathcal H_c$ and a subsequent query $i\in\mathcal Q_c$ in chunk $c$, the partial derivatives of the attention output $o_i$ in Eq.~\eqref{eq:attention} with respect to channel $t$ are
\begin{equation}
 \frac{\partial o_i}{\partial v_{j,t}}=p_{ij}e_t,\quad
 \frac{\partial o_i}{\partial k_{j,t}}=\beta p_{ij}q_{i,t}(v_j-o_i),
\label{eq:attention_jac}
\end{equation}
where $e_t$ is a standard basis vector. Value errors propagate only through the attention weights $p_{ij}$, whereas key errors are additionally modulated by the query component $q_{i,t}$ and the residual $(v_j-o_i)$. Summing the squared Euclidean norms of the partial derivatives over all causal interactions yields the sensitivity scores:
\begin{equation}
 h^V_t=\sum_{\substack{c,\,i\in\mathcal Q_c\\j\in\mathcal H_c}}p_{ij}^2,\quad
 h^K_t=\beta^2\sum_{\substack{c,\,i\in\mathcal Q_c\\j\in\mathcal H_c}}
 q_{i,t}^2p_{ij}^2\norm{v_j-o_i}_2^2.
\label{eq:sensitivity}
\end{equation}
These scores characterize the local influence of each cached channel on downstream attention. Value sensitivity $h^V_t$ is shared across channels within a head; key sensitivity $h^K_t$ varies by channel and is averaged over adjacent RoPE channel pairs to align with the pre-rotation projection space. The metric is evaluated analytically on quantized trajectories with fixed queries, without backpropagation across steps (see Appendix~\ref{app:derivation} for more details).

\begin{table*}[!t]
\centering
\caption{\textbf{WBench results at W3A8 and W4A8.} Aest.: aesthetic quality; Image: imaging quality; Image$_{\mathrm{tail}}$: imaging quality over the final 3\,s; Subj.: subject consistency; Backgr.: background consistency; HPSv3: Human Preference Score v3; Spatial: spatial consistency; Plaus.: visual plausibility; Geom.: geometric consistency; Nav.: navigation trajectory. All variants use full-history KV caching. Shaded + Ours rows apply \method{} to the preceding baseline. Bold marks pairwise improvements; ties are unmarked.}
\label{tab:primary-results}
\fontsize{7}{8}\selectfont\setlength{\tabcolsep}{1.5pt}
\renewcommand{\arraystretch}{1.06}
\begin{tabularx}{\textwidth}{@{}lc*{10}{>{\centering\arraybackslash}X}@{}}
\toprule
\multirow{2}{*}{Method} & \multirow{2}{*}{\shortstack{Bits\\(W/A)}} & \multicolumn{5}{c}{VBench-derived} & \multicolumn{5}{c}{WBench}\\
\cmidrule(lr){3-7}\cmidrule(lr){8-12}
 & & Aest.$\uparrow$ & Image$\uparrow$ & Image$_{\mathrm{tail}}$$\uparrow$ & Subj.$\uparrow$ & Backgr.$\uparrow$ & HPSv3$\uparrow$ & Spatial$\uparrow$ & Plaus.$\uparrow$ & Geom.$\uparrow$ & Nav.$\uparrow$\\
\midrule
\modelband{12}{\hyworldsetting}
\midrule
BF16 & 16/16 & 62.65 & 68.79 & 68.44 & 89.44 & 91.94 & 65.79 & 78.79 & 57.96 & 93.17 & 79.60\\
\midrule
GPTQ & 3/8 & 46.29 & 49.66 & 39.80 & 83.85 & 83.78 & 29.26 & 62.31 & 56.81 & 93.29 & 69.40\\
\rowcolor{methodshade}
\quad + Ours & 3/8 & \textbf{50.21} & \textbf{51.73} & \textbf{41.37} & \textbf{85.17} & \textbf{85.64} & \textbf{37.41} & \textbf{65.54} & \textbf{57.20} & \textbf{93.74} & \textbf{70.19}\\
TurboBoA & 3/8 & 59.50 & 60.22 & 56.27 & 86.14 & 88.58 & 46.19 & 72.24 & 55.76 & 93.25 & 76.46\\
\rowcolor{methodshade}
\quad + Ours & 3/8 & \textbf{62.74} & \textbf{64.51} & \textbf{61.71} & \textbf{87.95} & \textbf{90.84} & \textbf{56.08} & \textbf{76.61} & \textbf{56.70} & \textbf{93.29} & \textbf{78.17}\\
SVDQuant$^{\dagger}$ & 3/8 & 58.47 & 61.06 & 57.51 & 86.22 & 89.24 & 52.24 & 71.72 & 56.10 & 94.01 & 73.92\\
\rowcolor{methodshade}
\quad + Ours & 3/8 & \textbf{59.01} & \textbf{61.93} & \textbf{58.19} & \textbf{86.90} & \textbf{89.26} & \textbf{53.19} & \textbf{72.72} & \textbf{56.12} & \textbf{94.29} & \textbf{74.70}\\
DVD-Quant & 3/8 & 56.64 & 59.25 & 51.82 & 87.37 & 88.34 & 51.00 & 69.44 & 55.91 & 93.94 & 71.39\\
\rowcolor{methodshade}
\quad + Ours & 3/8 & \textbf{58.73} & \textbf{61.54} & \textbf{55.38} & \textbf{88.08} & \textbf{89.49} & \textbf{55.36} & \textbf{71.51} & \textbf{56.01} & \textbf{94.32} & \textbf{71.74}\\
\midrule
GPTQ & 4/8 & 62.93 & 66.43 & 65.33 & 88.94 & 91.10 & 60.75 & 77.27 & 56.90 & \textbf{93.74} & 76.87\\
\rowcolor{methodshade}
\quad + Ours & 4/8 & \textbf{62.95} & \textbf{68.14} & \textbf{67.50} & \textbf{89.86} & \textbf{91.87} & \textbf{64.01} & \textbf{78.47} & \textbf{57.55} & 93.50 & \textbf{77.22}\\
TurboBoA & 4/8 & 63.03 & 65.20 & 63.45 & 87.95 & 90.58 & 57.34 & 76.23 & 56.92 & 92.82 & 78.96\\
\rowcolor{methodshade}
\quad + Ours & 4/8 & 63.03 & \textbf{67.82} & \textbf{66.77} & \textbf{89.08} & \textbf{91.92} & \textbf{63.23} & \textbf{78.20} & \textbf{58.02} & \textbf{93.55} & \textbf{78.99}\\
SVDQuant$^{\dagger}$ & 4/8 & 62.89 & 67.70 & 66.78 & 88.47 & 91.77 & 63.75 & 78.75 & \textbf{58.27} & 93.50 & 79.16\\
\rowcolor{methodshade}
\quad + Ours & 4/8 & \textbf{62.92} & \textbf{67.86} & \textbf{67.00} & \textbf{89.10} & \textbf{91.95} & \textbf{64.20} & \textbf{78.87} & 58.25 & \textbf{93.53} & \textbf{79.22}\\
DVD-Quant & 4/8 & 62.43 & 66.37 & 64.59 & 88.92 & 91.11 & 60.92 & 75.81 & 56.69 & 93.57 & 77.11\\
\rowcolor{methodshade}
\quad + Ours & 4/8 & \textbf{62.59} & \textbf{67.09} & \textbf{65.62} & \textbf{89.23} & \textbf{91.55} & \textbf{62.84} & \textbf{76.69} & \textbf{57.37} & \textbf{93.73} & \textbf{77.40}\\
\midrule
\modelband{12}{\lingbotsmallsetting}
\midrule
BF16 & 16/16 & 63.02 & 65.97 & 64.33 & 88.14 & 93.19 & 69.26 & 82.93 & 61.41 & 92.98 & 65.85\\
\midrule
GPTQ & 3/8 & 45.96 & 48.96 & 41.11 & 79.26 & 83.59 & 22.13 & 62.50 & 55.74 & 91.65 & 67.45\\
\rowcolor{methodshade}
\quad + Ours & 3/8 & \textbf{51.62} & \textbf{54.35} & \textbf{47.64} & \textbf{80.69} & \textbf{86.15} & \textbf{34.38} & \textbf{68.13} & \textbf{56.26} & \textbf{92.98} & \textbf{67.59}\\
TurboBoA & 3/8 & 60.84 & 59.41 & 54.04 & 85.47 & 91.06 & 56.32 & 78.28 & 58.93 & 94.04 & 65.76\\
\rowcolor{methodshade}
\quad + Ours & 3/8 & \textbf{62.84} & \textbf{62.98} & \textbf{59.72} & \textbf{87.60} & \textbf{92.70} & \textbf{64.24} & \textbf{81.96} & \textbf{61.01} & \textbf{94.28} & \textbf{66.10}\\
SVDQuant$^{\dagger}$ & 3/8 & 57.52 & 60.93 & 58.27 & 82.72 & 89.54 & 51.49 & 75.09 & 58.13 & 93.27 & 65.92\\
\rowcolor{methodshade}
\quad + Ours & 3/8 & \textbf{58.76} & \textbf{61.15} & \textbf{59.25} & \textbf{84.40} & \textbf{90.19} & \textbf{54.74} & \textbf{77.26} & \textbf{58.65} & \textbf{93.51} & \textbf{65.95}\\
DVD-Quant & 3/8 & 60.60 & 62.16 & 58.07 & 87.02 & 91.61 & 60.80 & 77.34 & 59.36 & \textbf{94.74} & 63.57\\
\rowcolor{methodshade}
\quad + Ours & 3/8 & \textbf{61.74} & \textbf{62.87} & \textbf{59.42} & \textbf{88.17} & \textbf{92.29} & \textbf{64.21} & \textbf{79.01} & \textbf{60.53} & 94.68 & \textbf{64.31}\\
\midrule
GPTQ & 4/8 & 62.30 & 64.36 & 62.46 & 86.16 & 92.70 & 65.39 & 82.33 & 61.00 & 93.08 & 65.27\\
\rowcolor{methodshade}
\quad + Ours & 4/8 & \textbf{62.52} & \textbf{65.09} & \textbf{63.44} & \textbf{87.00} & \textbf{92.98} & \textbf{66.77} & \textbf{82.70} & \textbf{61.30} & \textbf{93.14} & \textbf{65.35}\\
TurboBoA & 4/8 & 63.13 & 64.80 & 62.72 & 87.91 & 93.05 & 67.23 & 82.02 & 61.50 & 93.81 & 66.01\\
\rowcolor{methodshade}
\quad + Ours & 4/8 & \textbf{63.30} & \textbf{65.33} & \textbf{63.48} & \textbf{88.28} & \textbf{93.12} & \textbf{68.19} & \textbf{82.17} & \textbf{61.68} & \textbf{93.85} & \textbf{66.30}\\
SVDQuant$^{\dagger}$ & 4/8 & 62.63 & 65.40 & 63.77 & \textbf{87.72} & 92.79 & 67.08 & 81.29 & 61.12 & 92.35 & 65.29\\
\rowcolor{methodshade}
\quad + Ours & 4/8 & \textbf{62.69} & \textbf{65.41} & \textbf{63.98} & 87.52 & \textbf{92.82} & \textbf{67.18} & \textbf{81.52} & \textbf{61.33} & \textbf{92.62} & \textbf{65.41}\\
DVD-Quant & 4/8 & 62.57 & 65.17 & 63.57 & 87.08 & 92.89 & 67.52 & 82.15 & 61.22 & 93.45 & 65.64\\
\rowcolor{methodshade}
\quad + Ours & 4/8 & \textbf{62.77} & \textbf{65.18} & \textbf{63.86} & \textbf{87.28} & \textbf{92.90} & \textbf{67.87} & \textbf{82.36} & \textbf{61.35} & \textbf{93.52} & \textbf{65.83}\\
\bottomrule
\end{tabularx}
\par\vspace{2pt}
\begin{minipage}{\textwidth}
\footnotesize
$\dagger$~For SVDQuant, the corresponding + Ours rows integrate \method{} into calibration of its native low-rank component, with quantization parameters fixed.
\end{minipage}
\end{table*}

Evaluating this metric reveals that KV cache channels contribute unequally to future predictions (Figure~\ref{fig:read-sensitivity-heatmap}), with median intra-layer max-to-min sensitivity ratios reaching $8.9\times$ for keys and $10.9\times$ for values. We therefore leverage these sensitivity scores to prioritize critical correction directions.

To prevent limited calibration trajectories from overlooking channels activated by other views or actions, we normalize and clip the square roots of the raw scores to obtain $s_t$ (see Appendix~\ref{app:calibration-details} for more details), define $w_t=s_t^2/\operatorname{mean}_u s_u^2$, and mix with a uniform prior:
\begin{equation}
 d_t=\sqrt{(1-\rho)+\rho w_t},\qquad
 D=\operatorname{diag}(d_1,\ldots,d_{d_{\mathrm{out}}}).
\label{eq:mild_metric}
\end{equation}
We use $\rho=0.25$ by default, giving $d_t^2=0.75+0.25w_t$ with a mean of $1$, to balance overall fidelity and temporal sensitivity.

Finally, combining the metric $D$ with input statistics, we compress the dense correction $\Delta W$ into an approximation of rank $r=32$. Let $L$ be the lower-triangular Cholesky factor of $X^{\mathsf T}X+\lambda I=LL^{\mathsf T}$. The optimal rank-$r$ correction is
\begin{equation}
 \medmuskip=2mu \thickmuskip=3mu \thinmuskip=2mu
 C^*\!=\!\operatorname*{arg\,min}_{\operatorname{rank}(C)\leq r}
 \norm{D(C-\Delta W)L}_F^2
 \!=\!D^{-1}[D\Delta W L]_rL^{-1},
\label{eq:compression}
\end{equation}
where $[\cdot]_r$ denotes rank-$r$ truncated SVD. Writing $E=C-\Delta W$, this objective is equivalent to $\norm{DEX^{\mathsf T}}_F^2+\lambda\norm{DE}_F^2$. Eq.~\eqref{eq:compression} uses the separable metric $D$ to approximate downstream attention error and exactly solves this rank-constrained weighted ridge regression problem (see Appendix~\ref{app:optimization} for more details).

\subsection{Recollection and Deployment}
\label{sec:refit}
Applying K/V projection corrections changes the distribution of historical context on which subsequent chunks depend, so we iteratively recollect rollout trajectories between calibration passes. Specifically, starting from $C_0=0$, pass $p$ first generates new quantized trajectories using the correction $C_{p-1}$ obtained in the preceding pass. We then refit the residual between the frozen base quantizer and the full-precision projection to obtain the correction $C_p$ for the current pass (see Algorithm~\ref{alg:calibration} in the Appendix~\ref{app:calibration-algorithm}).

At inference, expressing the final low-rank correction matrix as $C^*=\gamma BA$ gives the corrected batched projection output:
\begin{equation}
 Y_{\qt+}=X_\qt W_\qt^{\mathsf T}+\gamma XA^{\mathsf T}B^{\mathsf T},
\label{eq:deploy}
\end{equation}
The auxiliary low-rank branch acts directly on row-wise pre-quantizer inputs $X$. Each target projection maintains only one static pair of low-rank factors $(A,B)$, shared across all generated chunks, denoising steps, and KV cache construction. Since attention sensitivity and the full-precision reference are evaluated only offline, online inference remains strictly causal and requires no full-precision model. For SVDQuant, the correction $C^*$ can be integrated directly into its native low-rank branch (Sec.~\ref{sec:experiments}); the complete integration formulas are provided in Appendix~\ref{app:calibration-details}.

\begin{table*}[!t]
\centering
\caption{\textbf{Generalization across models and scales.} GPTQ and TurboBoA results on Matrix-Game 2.0 and LingBot-World 2.0 14B.}
\label{tab:generalization}
\fontsize{7}{8}\selectfont\setlength{\tabcolsep}{1.5pt}
\renewcommand{\arraystretch}{1.06}
\begin{tabularx}{\textwidth}{@{}lc*{10}{>{\centering\arraybackslash}X}@{}}
\toprule
\multirow{2}{*}{Method} & \multirow{2}{*}{\shortstack{Bits\\(W/A)}} & \multicolumn{5}{c}{VBench-derived} & \multicolumn{5}{c}{WBench}\\
\cmidrule(lr){3-7}\cmidrule(lr){8-12}
 & & Aest.$\uparrow$ & Image$\uparrow$ & Image$_{\mathrm{tail}}$$\uparrow$ & Subj.$\uparrow$ & Backgr.$\uparrow$ & HPSv3$\uparrow$ & Spatial$\uparrow$ & Plaus.$\uparrow$ & Geom.$\uparrow$ & Nav.$\uparrow$\\
\midrule
\modelband{12}{\matrixgamesetting}
\midrule
BF16 & 16/16 & 55.76 & 60.39 & 58.82 & 83.24 & 88.49 & 46.78 & 76.09 & 56.32 & 87.70 & 78.16\\
\midrule
GPTQ & 3/8 & 46.97 & 54.56 & 51.63 & 81.20 & 85.50 & 27.13 & 67.95 & 52.88 & \textbf{90.68} & 76.53\\
\rowcolor{methodshade}
\quad + Ours & 3/8 & \textbf{50.63} & \textbf{56.81} & \textbf{53.88} & \textbf{82.35} & \textbf{86.98} & \textbf{33.78} & \textbf{70.71} & \textbf{53.65} & 90.63 & \textbf{76.95}\\
TurboBoA & 3/8 & 56.75 & 59.39 & 57.23 & 83.30 & 89.61 & 46.98 & 74.89 & 56.03 & 90.23 & 73.79\\
\rowcolor{methodshade}
\quad + Ours & 3/8 & \textbf{57.84} & \textbf{60.35} & \textbf{58.23} & \textbf{84.36} & \textbf{90.21} & \textbf{50.56} & \textbf{75.98} & \textbf{56.64} & \textbf{90.52} & \textbf{75.39}\\
\midrule
GPTQ & 4/8 & 55.67 & 60.02 & 58.30 & 82.78 & 88.41 & 44.83 & 75.98 & 55.34 & 89.63 & 77.32\\
\rowcolor{methodshade}
\quad + Ours & 4/8 & \textbf{55.94} & \textbf{60.43} & \textbf{58.68} & \textbf{83.19} & \textbf{88.58} & \textbf{46.36} & \textbf{76.92} & \textbf{55.88} & \textbf{89.66} & \textbf{77.74}\\
TurboBoA & 4/8 & 57.59 & 61.12 & 59.71 & 83.53 & 89.78 & 50.45 & 76.64 & 56.45 & 89.26 & 76.25\\
\rowcolor{methodshade}
\quad + Ours & 4/8 & \textbf{58.31} & \textbf{61.69} & \textbf{60.13} & \textbf{84.24} & \textbf{90.17} & \textbf{52.25} & \textbf{77.10} & \textbf{56.68} & \textbf{89.77} & \textbf{77.23}\\
\midrule
\modelband{12}{\lingbotlargesetting}
\midrule
BF16 & 16/16 & 60.93 & 67.54 & 67.12 & 87.88 & 91.00 & 70.05 & 83.74 & 60.58 & 85.61 & 84.48\\
\midrule
GPTQ & 3/8 & 57.10 & 59.69 & 56.43 & 86.46 & 89.29 & 54.93 & 81.91 & 57.12 & 89.02 & 82.99\\
\rowcolor{methodshade}
\quad + Ours & 3/8 & \textbf{58.58} & \textbf{62.68} & \textbf{60.43} & \textbf{87.68} & \textbf{90.07} & \textbf{60.47} & \textbf{83.98} & \textbf{58.73} & \textbf{90.59} & \textbf{83.79}\\
TurboBoA & 3/8 & 60.33 & 63.70 & 62.30 & 88.16 & 91.09 & 64.30 & 83.97 & 60.73 & 88.83 & 82.93\\
\rowcolor{methodshade}
\quad + Ours & 3/8 & \textbf{61.19} & \textbf{66.29} & \textbf{65.42} & \textbf{88.82} & \textbf{91.38} & \textbf{68.64} & \textbf{84.19} & \textbf{61.54} & \textbf{89.45} & \textbf{83.55}\\
\midrule
GPTQ & 4/8 & 60.40 & 66.54 & 65.80 & 87.48 & 90.98 & 68.16 & 84.38 & 60.85 & 86.86 & 84.31\\
\rowcolor{methodshade}
\quad + Ours & 4/8 & \textbf{60.66} & \textbf{67.05} & \textbf{66.51} & \textbf{87.89} & \textbf{91.11} & \textbf{69.23} & \textbf{84.78} & \textbf{60.92} & \textbf{87.65} & \textbf{84.47}\\
TurboBoA & 4/8 & 61.19 & 66.23 & 65.60 & 88.06 & 91.24 & 69.03 & 85.18 & 60.81 & 86.74 & 84.42\\
\rowcolor{methodshade}
\quad + Ours & 4/8 & \textbf{61.30} & \textbf{67.09} & \textbf{66.59} & \textbf{88.15} & \textbf{91.40} & \textbf{70.10} & \textbf{85.32} & \textbf{61.09} & \textbf{87.23} & \textbf{84.98}\\
\bottomrule
\end{tabularx}
\end{table*}

\section{Experiments}
\label{sec:experiments}

\subsection{Experimental Setup}
\paragraph{Models and baselines.}
To cover models of different scales, we conduct quantization comparisons on HY-World 1.5~\cite{hyworld2025,worldplay2025} and LingBot-World 2.0 1.3B~\cite{gao2026infinite}, applying and enhancing four methods, GPTQ~\cite{frantar2022gptq}, TurboBoA~\cite{kim2026turboboa}, SVDQuant~\cite{li2024svdquant}, and DVD-Quant~\cite{li2026dvd}, under W3A8 and W4A8 quantization settings. To examine their generalization, we further evaluate on Matrix-Game 2.0~\cite{he2025matrix} and LingBot-World 2.0 14B~\cite{gao2026infinite}. Each model's generation horizon is determined by the length over which BF16 can stably generate complete trajectories in preliminary experiments. All variants of the same model share the same horizon and sampling configuration to ensure fair comparisons.

\paragraph{Calibration and generation.}
During calibration, we select 16 calibration trajectories~\cite{ying2026wbench,wang2026spatialvid,zhou2026worldmembench} using greedy $k$-center selection~\cite{sener2017active} over full-precision trajectory descriptors to account for trajectory diversity. For residual fitting, all methods except SVDQuant introduce LoRA with rank $r=32$. SVDQuant ($\dagger$) already contains a low-rank branch, so it requires no additional branch: we refit its native K/V branch at the original rank, keeping the parameter count unchanged. During generation, all variants use full-history KV cache to retain K/V states from preceding chunks.

\paragraph{Evaluation metrics.}
We use multiple VBench-derived metrics~\cite{huang2024vbench} in WBench~\cite{ying2026wbench} to comprehensively evaluate the visual quality and temporal consistency of generated videos. To assess whether our method effectively mitigates quality degradation toward the end of long videos, we additionally define a tail imaging-quality metric, Image$_{\mathrm{tail}}$, which measures the MUSIQ~\cite{ke2021musiq} image-quality score over the final 3\,s of each video. We also use WBench dimensions such as navigation ability and visual plausibility as supplementary behavioral measures. Appendix~\ref{app:implementation} provides the complete calibration procedure and evaluation protocol.

\begin{figure*}[!t]
\centering
\includegraphics[width=\linewidth]{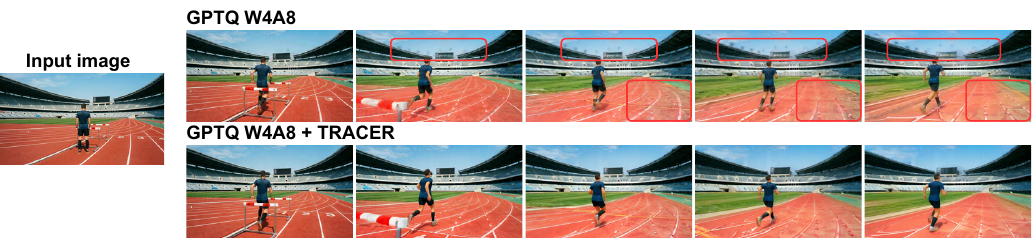}
\caption{\textbf{Qualitative comparison on HY-World 1.5 (GPTQ W4A8).} Columns show matching rollout frames for the baseline (top) and +\,\method{} (bottom). Red boxes highlight progressive baseline degradation, which \method{} effectively resolves.}
\label{fig:qualitative-main}
\end{figure*}

\subsection{Primary Results on HY-World 1.5 and LingBot-World 2.0 1.3B}
Table~\ref{tab:primary-results} presents the main quantitative comparisons when our method is combined with different base quantizers. With \method{}, overall imaging quality (Image) improves by an average of 2.43 and 0.81 points under W3A8 and W4A8, respectively. In particular, LingBot-World 2.0 1.3B achieves a substantial gain of up to 5.39 points with GPTQ W3A8. More importantly, these improvements are especially pronounced in the later stages of long-video generation: mean gains in tail imaging quality, Image$_{\mathrm{tail}}$, reach 3.22 and 1.12 points under W3A8 and W4A8, respectively. These results strongly indicate that our K/V error compensation mechanism effectively suppresses temporal drift accumulated during long-horizon generation.

Beyond single-frame imaging fidelity, subject, background, and spatial consistency also improve steadily across quantization configurations. Although calibration does not explicitly optimize navigation or visual plausibility, \method{} largely preserves performance on these metrics, with improvements in several configurations. This indicates that improving the underlying K/V representations also helps maintain the model's higher-level action control and world-modeling capabilities. Additional results under W4A6 are provided in Appendix~\ref{app:activation-precision}.

\subsection{Generalization Across Model Architectures and Scales}
\label{sec:generalization}
To evaluate generalization across diverse model architectures and scales, Table~\ref{tab:generalization} extends our evaluation to two distinct backbones: Matrix-Game 2.0, a compact model with a different architectural design, and LingBot-World 2.0 14B, a scaled-up foundation model with $10\times$ more parameters (see Appendix~\ref{app:generalization-additional} for more results). Using the exact same calibration budget and hyperparameters, \method{} consistently boosts both overall and late-stage imaging quality (Image$_{\mathrm{tail}}$) while substantially enhancing subject and background temporal consistency. Notably, \method{} effectively mitigates severe W3A8 degradation on the compact Matrix-Game 2.0 and recovers near-BF16 generation fidelity on the 14B model, confirming that our sensitivity-aware correction transfers seamlessly across model families, parameter scales, and bit-widths.

\subsection{Qualitative Comparisons}
\label{sec:qualitative}
Figure~\ref{fig:qualitative-main} shows temporally aligned trajectories from HY-World 1.5 under GPTQ W4A8. The baseline exhibits severe texture blurring and reduced contrast in later chunks, whereas \method{} preserves the stadium roof and clear track boundaries throughout generation. Additional qualitative comparisons are provided in Appendix~\ref{app:qualitative}.

\subsection{Comparison with Existing Low-Rank Reconstruction Methods}
\label{sec:low-rank-comparison}
Using a frozen HY-World 1.5 model with GPTQ W3A8, Table~\ref{tab:low-rank-comparison} compares different rank-32 K/V correction strategies, each introducing exactly the same 11.80M additional BF16 parameters. The baselines are: (1) residual reduced-rank regression (Residual RRR), which directly fits output residuals that include activation quantization error without attention-response weighting; (2) LoRC~\cite{yao2024exploring}, which applies truncated singular value decomposition (SVD) only to static weight error; and (3) QERA-Exact~\cite{zhang2025qera}, which penalizes weight error via activation second moments. All methods use the same projection scope and calibration protocol.
\begin{table}[t]
\centering
\caption{\textbf{Low-rank reconstruction on HY-World 1.5 (GPTQ W3A8).} All corrections use the same K/V projections and rank.}
\label{tab:low-rank-comparison}
\scriptsize
\setlength{\tabcolsep}{1.5pt}
\renewcommand{\arraystretch}{1.06}
\begin{tabularx}{\linewidth}{@{}l*{2}{>{\hsize=.94\hsize\centering\arraybackslash}X}>{\hsize=1.24\hsize\centering\arraybackslash}X*{2}{>{\hsize=.94\hsize\centering\arraybackslash}X}@{}}
\toprule
Method & Aest.$\uparrow$ & Image$\uparrow$ & Image$_{\mathrm{tail}}$$\uparrow$ & Subj.$\uparrow$ & Backgr.$\uparrow$\\
\midrule
GPTQ & 46.29 & 49.66 & 39.80 & 83.85 & 83.78\\
\quad + Residual RRR & 47.87 & 50.11 & 39.12 & 84.00 & 84.50\\
\quad + LoRC & 48.80 & 50.73 & 39.69 & 84.40 & 84.88\\
\quad + QERA-Exact & 48.31 & 51.35 & 41.09 & 84.01 & 84.57\\
\rowcolor{methodshade}
\quad + Ours & \textbf{50.21} & \textbf{51.73} & \textbf{41.37} & \textbf{85.17} & \textbf{85.64}\\
\bottomrule
\end{tabularx}
\end{table}

Residual RRR performs worse even than LoRC, which compensates only for weight error. This indicates that simply fitting local output residuals without appropriate guidance on correction directions does not guarantee better downstream generation quality. In contrast, \method{} achieves the best scores on all five metrics. In particular, its Image$_{\mathrm{tail}}$ reaches 41.37, exceeding Residual RRR (39.12) and QERA-Exact (41.09). These comparisons substantiate the necessity and effectiveness of using causal attention sensitivity to prioritize error-correction directions.

\subsection{Ablation Study}
\label{sec:ablations}
Using HY-World 1.5 with GPTQ W3A8, Table~\ref{tab:calibration-ablations} ablates causal attention sensitivity, scale clipping, and prior mixing strength with 16 calibration trajectories and rank $r=32$.
\begin{table}[t]
\centering
\caption{\textbf{Ablations on HY-World 1.5 (GPTQ W3A8).}}
\label{tab:calibration-ablations}
\scriptsize
\setlength{\tabcolsep}{1.5pt}
\renewcommand{\arraystretch}{1.06}
\begin{tabularx}{\linewidth}{@{}l*{2}{>{\hsize=.94\hsize\centering\arraybackslash}X}>{\hsize=1.24\hsize\centering\arraybackslash}X*{2}{>{\hsize=.94\hsize\centering\arraybackslash}X}@{}}
\toprule
Setting & Aest.$\uparrow$ & Image$\uparrow$ & Image$_{\mathrm{tail}}$$\uparrow$ & Subj.$\uparrow$ & Backgr.$\uparrow$\\
\midrule
\multicolumn{6}{@{}l}{\textit{(a) Causal attention sensitivity}}\\
Head-only & 49.07 & 50.74 & 39.29 & 84.85 & 85.36\\
\rowcolor{methodshade}
Full & \textbf{50.21} & \textbf{51.73} & \textbf{41.37} & \textbf{85.17} & \textbf{85.64}\\
\midrule
\multicolumn{6}{@{}l}{\textit{(b) Sensitivity clipping}}\\
Without & 48.68 & 50.95 & 39.53 & 84.60 & 84.89\\
\rowcolor{methodshade}
With & \textbf{50.21} & \textbf{51.73} & \textbf{41.37} & \textbf{85.17} & \textbf{85.64}\\
\midrule
\multicolumn{6}{@{}l}{\textit{(c) Mixture strength $\rho$}}\\
$0.125$ & 49.68 & 51.53 & 40.66 & 84.75 & 85.46\\
\rowcolor{methodshade}
$0.25$ & \textbf{50.21} & \textbf{51.73} & \textbf{41.37} & \textbf{85.17} & \textbf{85.64}\\
$0.375$ & 49.69 & 51.11 & 39.59 & 84.78 & 85.37\\
$0.5$ & 48.04 & 50.19 & 39.08 & 84.21 & 84.57\\
\bottomrule
\end{tabularx}
\end{table}

\paragraph{Channel-specific key sensitivity.}
We first construct a \emph{Head-only} baseline that broadcasts the sum of squared historical attention weights within each head to all of its K/V channels. Although this simplification retains the exact value sensitivity $h^V_t$, it ignores intra-head variations across key channels by omitting the query-coordinate factor $q_{i,t}$ and value-residual term $(v_j-o_i)$ in Eq.~\eqref{eq:sensitivity}. As shown in Table~\ref{tab:calibration-ablations}(a), incorporating full channel-level sensitivity substantially outperforms this coarse Head-only baseline in both generation quality and temporal consistency, underscoring the necessity of fine-grained, channel-specific key weighting.

\paragraph{Scale clipping and prior mixing.}
Table~\ref{tab:calibration-ablations}(b) shows that removing sensitivity-scale clipping noticeably reduces both overall generation quality and late-stage stability. This indicates that suppressing extreme sensitivity outliers before low-rank compression is crucial. Among the tested mixing coefficients $\rho\in\{0.125,0.25,0.375,0.5\}$, $\rho=0.25$ achieves the best overall performance, and its two neighboring moderate settings both outperform the more aggressive $\rho=0.5$ (Table~\ref{tab:calibration-ablations}(c)). This suggests that retaining a uniform reconstruction prior while emphasizing highly sensitive channels helps preserve overall representation fidelity.

\paragraph{Native low-rank branch rank ablation.}
Table~\ref{tab:svdquant-rank} investigates the effect of varying the rank $r$ of SVDQuant's native K/V low-rank branches on HY-World 1.5 at W3A8. For each tested rank $r\in\{8,16,32\}$, \method{} only refits SVDQuant's existing low-rank branches, introducing no additional parameters. Since changing the rank also affects the baseline model's representational capacity, we compare each calibrated model with the original baseline at the same rank. Across these low-rank capacity constraints, \method{} consistently improves video imaging fidelity and temporal consistency, demonstrating its adaptability.
\begin{table}[t]
\centering
\caption{\textbf{Native-branch rank on HY-World 1.5 (SVDQuant W3A8).} + Ours refits existing K/V branches at each rank.}
\label{tab:svdquant-rank}
\scriptsize
\setlength{\tabcolsep}{1.5pt}
\renewcommand{\arraystretch}{1.06}
\begin{tabularx}{\linewidth}{@{}l*{2}{>{\hsize=.94\hsize\centering\arraybackslash}X}>{\hsize=1.24\hsize\centering\arraybackslash}X*{2}{>{\hsize=.94\hsize\centering\arraybackslash}X}@{}}
\toprule
Method & Aest.$\uparrow$ & Image$\uparrow$ & Image$_{\mathrm{tail}}$$\uparrow$ & Subj.$\uparrow$ & Backgr.$\uparrow$\\
\midrule
\multicolumn{6}{@{}l}{\textit{Rank $r=8$}}\\
SVDQuant & 57.33 & 59.04 & 51.94 & 86.64 & 89.06\\
\rowcolor{methodshade}
\quad + Ours & \textbf{58.35} & \textbf{60.34} & \textbf{54.00} & \textbf{86.84} & \textbf{89.14}\\
\midrule
\multicolumn{6}{@{}l}{\textit{Rank $r=16$}}\\
SVDQuant & 58.25 & 59.62 & 51.85 & 86.85 & 88.71\\
\rowcolor{methodshade}
\quad + Ours & \textbf{58.72} & \textbf{60.72} & \textbf{54.95} & \textbf{87.34} & \textbf{88.90}\\
\midrule
\multicolumn{6}{@{}l}{\textit{Rank $r=32$}}\\
SVDQuant & 58.47 & 61.06 & 57.51 & 86.22 & 89.24\\
\rowcolor{methodshade}
\quad + Ours & \textbf{59.01} & \textbf{61.93} & \textbf{58.19} & \textbf{86.90} & \textbf{89.26}\\
\bottomrule
\end{tabularx}
\end{table}

Appendix~\ref{app:additional-ablations} further reports ablations on the number of calibration passes and the source of generation trajectories, highlighting the advantage of calibration using the model's own quantized histories over full-precision histories.

\subsection{Inference Efficiency}
\label{sec:efficiency}
Table~\ref{tab:inference-efficiency} compares BF16, GPTQ W4A8, and GPTQ + \method{} on RTX 5880 Ada GPUs (48\,GiB each) for $\sim$5\,s videos at 16\,fps with full-history KV caching, reporting five-run median latency (after five warmups) and peak allocated memory under a unified runtime~\cite{moens2024pinmem,pytorchconv3dmemory,pytorch2024dynamocache}. As BF16 LingBot-World 2.0 14B runs out of memory on one or two GPUs, we compare its variants on four GPUs; other models use one GPU.

\begin{table}[t]
\centering
\caption{\textbf{Storage, memory, and latency on RTX 5880 Ada (48\,GiB per GPU).} GPTQ uses W4A8; videos last approximately 5\,s at 16\,fps with full-history KV caching. LingBot-World 2.0 14B is measured on four GPUs$^{\ddagger}$ because BF16 runs out of memory on one or two GPUs; all other models use one GPU. Blue parentheses show reductions from BF16.}
\label{tab:inference-efficiency}
\fontsize{6.5}{7.7}\selectfont
\setlength{\tabcolsep}{1pt}
\renewcommand{\arraystretch}{1.15}
\begin{tabularx}{\columnwidth}{@{}l >{\centering\arraybackslash}X >{\centering\arraybackslash}X >{\centering\arraybackslash}X >{\centering\arraybackslash}X@{}}
\toprule
Method & \mbox{Storage (GiB)$\downarrow$} & \mbox{Model (GiB)$\downarrow$} & \mbox{Peak (GiB)$\downarrow$} & \mbox{Latency (s)$\downarrow$} \\
\midrule
\modelband{5}{\textbf{LingBot-World 2.0 1.3B} ($832\times480$)}
BF16 & 3.18 & 3.66 & 16.88 & 26.56 \\
GPTQ & 0.85 {\color{blue}($-73.36\%$)} & 1.32 {\color{blue}($-63.85\%$)} & 14.58 {\color{blue}($-13.64\%$)} & 24.79 {\color{blue}($-6.67\%$)} \\
\rowcolor{methodshade}
\quad + Ours & 0.86 {\color{blue}($-73.02\%$)} & 1.33 {\color{blue}($-63.55\%$)} & 14.59 {\color{blue}($-13.58\%$)} & 25.30 {\color{blue}($-4.77\%$)} \\
\midrule
\modelband{5}{\textbf{LingBot-World 2.0 14B} ($832\times480$, $4\times$ GPU$^{\ddagger}$)}
BF16 & 34.54 & 35.01 & 43.09 & 32.42 \\
GPTQ & 9.07 {\color{blue}($-73.75\%$)} & 9.55 {\color{blue}($-72.74\%$)} & 17.63 {\color{blue}($-59.09\%$)} & 26.47 {\color{blue}($-18.34\%$)} \\
\rowcolor{methodshade}
\quad + Ours & 9.12 {\color{blue}($-73.61\%$)} & 9.59 {\color{blue}($-72.60\%$)} & 17.68 {\color{blue}($-58.98\%$)} & 26.89 {\color{blue}($-17.05\%$)} \\
\midrule
\modelband{5}{\textbf{HY-World 1.5} ($832\times480$)}
BF16 & 9.86 & 11.17 & 27.66 & 14.18 \\
GPTQ & 2.62 {\color{blue}($-73.48\%$)} & 3.93 {\color{blue}($-64.83\%$)} & 20.43 {\color{blue}($-26.14\%$)} & 11.78 {\color{blue}($-16.90\%$)} \\
\rowcolor{methodshade}
\quad + Ours & 2.64 {\color{blue}($-73.25\%$)} & 3.95 {\color{blue}($-64.63\%$)} & 20.46 {\color{blue}($-26.03\%$)} & 12.13 {\color{blue}($-14.45\%$)} \\
\midrule
\modelband{5}{\textbf{Matrix-Game 2.0} ($640\times352$)}
BF16 & 3.02 & 5.61 & 15.02 & 8.15 \\
GPTQ & 0.79 {\color{blue}($-73.84\%$)} & 3.39 {\color{blue}($-39.67\%$)} & 12.89 {\color{blue}($-14.22\%$)} & 7.16 {\color{blue}($-12.09\%$)} \\
\rowcolor{methodshade}
\quad + Ours & 0.80 {\color{blue}($-73.48\%$)} & 3.40 {\color{blue}($-39.48\%$)} & 12.90 {\color{blue}($-14.14\%$)} & 7.20 {\color{blue}($-11.68\%$)} \\
\bottomrule
\end{tabularx}
\par\vspace{2pt}
\begin{minipage}{\columnwidth}
\scriptsize
\end{minipage}
\end{table}

Compared with GPTQ, \method{} adds at most 2.95\% latency and 0.05\,GiB peak memory. Relative to BF16, it lowers latency by 4.77\%--14.45\% and memory by 13.58\%--26.03\% on single-GPU models, and by 17.05\% and 58.98\% on four-GPU 14B. The memory freed by quantization also allows overlapped GPU T5, lowering + Ours to 22.47\,s ($-30.68\%$; Table~\ref{tab:lingbot-4gpu-scaling} in Appendix~\ref{app:efficiency-costs}). On one GPU, GPTQ / + Ours run 14B in 68.55 / 69.20\,s at 41.52 / 41.56\,GiB peak (Table~\ref{tab:system-optimization} in Appendix~\ref{app:efficiency-costs}). Kernel profiling~\cite{humming2026} shows W4A8 accelerates linearGEMMs by up to $2.21\times$ ($1.93\times$ net) and cuts denoiser GPU time by up to 29.8\%, whereas unquantized attention and VAE dilute end-to-end gains. Offloading causal VAE decoding to a second GPU further cuts latency by 5.8\%--38.6\% with bit-exact latents (see Appendix~\ref{app:efficiency-costs} for full details).

\section{Conclusion}
\label{sec:conclusion}
In this paper, we identified K/V projections across KV cache construction and chunk denoising as the primary bottleneck driving long-horizon degradation in quantized causal world models. To address this, we introduced \method{}, a gradient-free, post-quantization K/V calibration framework guided by \emph{causal attention sensitivity}. By coupling first-order downstream attention sensitivity with input statistics along self-generated quantized rollouts, \method{} fits closed-form low-rank K/V corrections while leaving base quantizers intact. Extensive evaluations across four causal world models and four quantizers demonstrate that \method{} substantially restores long-horizon visual quality and temporal consistency with negligible overhead ($\leq\!2.95\%$ latency), preserving the memory and speed benefits of low-bit deployment.

\section*{LLM Usage Statement}
OpenAI ChatGPT/Codex assisted with manuscript drafting and editing, literature discovery, mathematical exposition, experimental planning, and code-related analysis. OpenAI GPT Image was used to generate schematic figure assets, which were manually assembled and edited in Canva.

\section*{Acknowledgement}
This work was supported by Ant Group Research Intern Program. We are grateful to our colleagues for their help and guidance throughout this project.

{
    \small
    \bibliographystyle{ieeenat_fullname}
    \bibliography{main}
}

\clearpage
\maketitlesupplementary
\appendix
\setcounter{dbltopnumber}{3}
\makeatletter
\setlength{\@fptop}{0pt}
\setlength{\@fpsep}{12pt}
\setlength{\@dblfptop}{0pt}
\setlength{\@dblfpsep}{12pt}
\makeatother

\section{Derivation of Causal Attention Sensitivity}
\label{app:derivation}
Causal attention sensitivity quantifies the local effect of small perturbations in the historical KV cache on downstream attention outputs. Suppose that the cached key or value at historical token $j$ has quantization error $\epsilon_j$. For a query $i$ from a subsequent chunk, a first-order Taylor expansion of the attention output at a fixed query vector gives $\delta o_i\approx J_{i\leftarrow j}\epsilon_j$. Taking a weighted sum of the output errors over subsequent queries yields the quadratic approximation
\begin{equation}
\begin{aligned}
 \sum_i\omega_i\norm{\delta o_i}_2^2
 &\approx \epsilon_j^{\mathsf T}H_j\epsilon_j,\\
 H_j&=\sum_i\omega_iJ_{i\leftarrow j}^{\mathsf T}J_{i\leftarrow j},
\end{aligned}
\label{eq:future}
\end{equation}
where $J_{i\leftarrow j}$ is the Jacobian of attention output $o_i$ with respect to historical cache entry $j$. We set all query weights $\omega_i$ to $1$ when computing sensitivity. Unless the local curvature matrix $H_j$ is isotropic, quantization errors of equal magnitude along different channel directions can have substantially different effects on downstream outputs. Taking the diagonal entries of $H_j$ gives the channel sensitivity scores defined in Sec.~\ref{sec:sensitivity}. These scores supply the nonuniform weighting component of the low-rank compression metric; Eq.~\eqref{eq:mild_metric} then regularizes the normalized channel weights by shrinking them toward a uniform prior.

We next derive the individual partial derivatives. Writing the attention logits as $a_{ij}=\beta q_i^{\mathsf T}k_j$, differentiation of the softmax probability $p_{il}$ gives
\begin{equation}
 \frac{\partial p_{il}}{\partial a_{ij}}=p_{il}(\mathbf 1_{l=j}-p_{ij}).
\end{equation}
Combining the attention output definition $o_i=\sum_lp_{il}v_l$ with the chain rule yields
\begin{align}
 \frac{\partial o_i}{\partial a_{ij}}
 &=\sum_l p_{il}(\mathbf 1_{l=j}-p_{ij})v_l\\
 &=p_{ij}(v_j-o_i).
\end{align}
Multiplying this expression by the inner-product derivative $\partial a_{ij}/\partial k_{j,t}=\beta q_{i,t}$ gives the derivative with respect to key channel $k_{j,t}$ in Eq.~\eqref{eq:attention_jac}. The derivative with respect to value channel $v_{j,t}$ follows directly from the linear weighted sum. Squaring the Euclidean norms of these derivatives and summing over all collected queries and historical KV cache token indices yields the channel sensitivity definition in Eq.~\eqref{eq:sensitivity}.

More generally, when several historical cache tokens are perturbed simultaneously, the total first-order attention response and its squared error norm expand as
\begin{equation}
\begin{aligned}
 \delta o_i&\approx\sum_jJ_{i\leftarrow j}\epsilon_j,\\
 \norm{\delta o_i}_2^2&\approx\sum_{j,l}\epsilon_j^{\mathsf T}
 J_{i\leftarrow j}^{\mathsf T}J_{i\leftarrow l}\epsilon_l.
\end{aligned}
\end{equation}
For efficient computation, our channel sensitivity scores accumulate only the block-diagonal and channel-diagonal terms over sampled reads, forming a \textbf{local diagonal Gauss--Newton surrogate metric}. This formulation makes the following simplifying assumptions: (1) it omits cross-token ($j\neq l$) and cross-channel coupling, changes in subsequent queries, and error propagation through multiple denoising steps; (2) derivatives are computed in the coordinates passed to the attention layer, and averaging scores within adjacent rotary positional embedding (RoPE) channel pairs approximately maps post-rotation key sensitivity back to linear-projection output channels, omitting the Jacobian of key normalization; (3) the global diagonal output metric $D$ is combined with input-statistics factor $L$ through $\norm{D(C-\Delta W)L}_F^2$, forming a separable surrogate objective without retaining sample-specific coupling between input activations and attention Jacobians.

\begin{table*}[!t]
\centering
\caption{\textbf{Calibration settings and estimated time.} Rank is per K/V projection. Rollouts use eight H20 GPUs; fitting uses one.}
\label{tab:calibration-configuration}
\footnotesize
\setlength{\tabcolsep}{3pt}
\renewcommand{\arraystretch}{1.15}
\begin{tabular*}{\textwidth}{@{\extracolsep{\fill}}lccccccccc@{}}
\toprule
Model & \shortstack{Calibration\\cases} & Rank $r$ & Passes $P$ & Mixture $\rho$ & Ridge $\eta$ & Scale $\alpha$ & \shortstack{Rollout\\GPUs} & \shortstack{Fitting\\GPUs} & \shortstack{Measured time\\(min)}\\
\midrule
LingBot-World 2.0 1.3B & 16 & 32 & 2 & 0.25 & 0.001 & 32 & 8 & 1 & $\sim\!8$\\
LingBot-World 2.0 14B & 16 & 32 & 2 & 0.25 & 0.001 & 32 & 8 & 1 & $\sim\!56$\\
HY-World 1.5 & 16 & 32 & 2 & 0.25 & 0.001 & 32 & 8 & 1 & $\sim\!30$\\
Matrix-Game 2.0 & 16 & 32 & 2 & 0.25 & 0.001 & 32 & 8 & 1 & $\sim\!12$\\
\bottomrule
\end{tabular*}
\par\smallskip
\begin{minipage}{\textwidth}
\footnotesize
The additive correction uses $\alpha=r=32$, giving $\gamma=\alpha/r=1$; SVDQuant refits its native low-rank branch.
\end{minipage}
\end{table*}

\section{Calibration Implementation Details}
\label{app:calibration-details}

\paragraph{Quantized operators and general residual targets.}
For a base quantized projection containing a frozen auxiliary high-precision branch $B_\qt(\cdot)$, its forward computation and calibration residual target $R$ can be written as
\begin{equation}
\begin{aligned}
 F_\qt(X)&=X_\qt W_\qt^{\mathsf T}+B_\qt(X)+\bm 1\bm b^{\mathsf T},\\
 R&=XW_\fp^{\mathsf T}-X_\qt W_\qt^{\mathsf T}-B_\qt(X).
\end{aligned}
\label{eq:target-general}
\end{equation}
Here $W_\qt$ denotes the dequantized weights of the low-bit path, and $\bm b$ is the shared bias of the full-precision and quantized projections, which cancels when computing the residual. During calibration, both projections receive the same pre-quantizer input activations $X$, while the low-bit path operates on the quantized inputs $X_\qt$. The residual target therefore captures both weight and activation quantization errors. For conventional quantizers without an auxiliary branch, setting $B_\qt(X)=0$ reduces the target to $R=XW_\fp^{\mathsf T}-X_\qt W_\qt^{\mathsf T}$. SVDQuant requires a slightly different residual target: calibration refits its native low-rank branch directly while keeping the underlying low-bit quantized residual path fixed, rather than freezing the native branch, as detailed below.

\paragraph{Refitting the SVDQuant native low-rank branch.}
To refit the complete SVDQuant native branch without adding parameters, let $S$ be its fixed positive-definite diagonal input-smoothing matrix, $Z=XS^{-1}$ the smoothed input activations, and $C_{\mathrm{ref}}$ its initial low-rank branch matrix. Define the fitting target as $T=F_\fp(X)-F_{\mathrm{res}}(Z)$, where $F_{\mathrm{res}}(\cdot)$ contains only the frozen low-bit quantized residual path and shared bias. Because $T$ does not subtract the current native-branch output, it represents the total residual required for \textbf{complete replacement} of that branch. We solve the following regularized least-squares problem, using the initial branch $C_{\mathrm{ref}}$ as a prior anchor:
\begin{equation}
 \min_{\operatorname{rank}(C)\leq r}\norm{(ZC^{\mathsf T}-T)D}_F^2
 +\lambda\norm{D(C-C_{\mathrm{ref}})S^{-1}}_F^2.
\end{equation}
Likewise, after eliminating the positive diagonal metric $D$, the unconstrained optimum $\bar C$ and the input Cholesky factor $L_S$ in the smoothed coordinates satisfy
\begin{equation}
\begin{aligned}
 H_S&=Z^{\mathsf T}Z+\lambda S^{-2}=L_SL_S^{\mathsf T},\\
 H_S\bar C^{\mathsf T}&=Z^{\mathsf T}T+\lambda S^{-2}C_{\mathrm{ref}}^{\mathsf T}.
\end{aligned}
\end{equation}
Completing the square and applying rank-$r$ truncated SVD gives the optimal low-rank replacement $C^*=D^{-1}[D\bar C L_S]_rL_S^{-1}$. The truncation rank $r$ matches the existing native-branch rank, and the reference anchor $C_{\mathrm{ref}}$ remains fixed at its initial value throughout calibration passes. This replaces the SVDQuant native branch in place within the smoothed activation coordinates.

\paragraph{Adaptive ridge regularization.}
We set $\lambda=\eta\max(\operatorname{tr}(G)/d_{\mathrm{in}},\varepsilon)$ so that regularization strength scales with the mean input-activation energy. We use the same relative multiplier $\eta=0.001$ for all models and quantizers (Table~\ref{tab:calibration-configuration}). The ridge term stabilizes residual reconstruction when sampled channels are strongly collinear or weakly activated. In particular, if the number of sampled input rows is smaller than the feature dimension $d_{\mathrm{in}}$, the unregularized Gram matrix $G=X^{\mathsf T}X$ is rank deficient. Introducing $\lambda>0$ ensures that $G+\lambda I$ is positive definite and the dense fit is unique. The data-fitting term then acts primarily along observed input directions, while regularization constrains components in the orthogonal complement.

\paragraph{Numerical construction of the response sensitivity metric.}
For a given K or V projection, let $h_t$ denote the raw channel sensitivity accumulated according to Eq.~\eqref{eq:sensitivity}; adjacent RoPE channel-pair averaging is applied only to key projections. Independently for each projection, we compute the clipped scales $s_t$ as
\begin{equation}
\begin{aligned}
 a_t&=\sqrt{\max(h_t,\varepsilon_h)},\\
 s_t&=\clip\!\left(
 \frac{a_t}{\max(\operatorname{mean}_u a_u,\varepsilon_d)},
 s_{\min},s_{\max}\right),
\end{aligned}
\label{eq:metric}
\end{equation}
where $\varepsilon_h,\varepsilon_d>0$ prevent division by zero or underflow, and $\operatorname{mean}_u a_u$ averages over all output channels of the current projection. We apply clipping bounds $s_{\min}=0.25$ and $s_{\max}=4$ before mixing with the uniform prior. Equation~\eqref{eq:mild_metric} then normalizes the squared clipped scales $s_t^2$ by their mean to obtain relative weights $w_t$, from which the diagonal metric $D$ is constructed. The processing order is therefore \textbf{square-root transformation and mean normalization $\rightarrow$ clipping $\rightarrow$ squared-scale renormalization $\rightarrow$ uniform-prior mixing}. Skipping squared-scale renormalization and directly mixing the linear scales $s_t$ with $1$ would change the effective loss weights in the quadratic objective, so we do not use that procedure.

The resulting effective channel weights satisfy $d_t^2\geq 1-\rho=0.75$ and $\operatorname{mean}_t d_t^2=1$. This lower bound preserves a nonzero reconstruction weight for every output channel. The two normalization steps make the interpretation of $\rho$ independent of the absolute scale of raw sensitivity scores, while clipping and shrinkage toward the uniform prior prevent the low-rank budget from concentrating excessively on a few outlier channels. In the final compression formula~\eqref{eq:compression}, left multiplication by $D$ applies channel-dependent sensitivity weighting, while the right factor $L$ retains the regularized input Gram statistics.

\paragraph{Explicit factor construction and inference deployment.}
Let $[D\Delta W L]_r=U_r\Sigma_r V_r^{\mathsf T}$ be the rank-$r$ truncated SVD of the weighted matrix, and define the scale $\gamma=\alpha/r$. For an auxiliary additive low-rank correction branch, we fix $\alpha=32$, giving $\gamma=1$ at the default rank $r=32$. We factorize the optimal low-rank correction as $C^*=\gamma BA$, with deployment factors
\begin{equation}
 A=\Sigma_r^{1/2}V_r^{\mathsf T}L^{-1},\qquad
 B=\gamma^{-1}D^{-1}U_r\Sigma_r^{1/2}.
\label{eq:factor}
\end{equation}
Right multiplication by $L^{-1}$ is implemented efficiently through a triangular solve, without forming the inverse explicitly. This construction splits the square roots of the singular values symmetrically between the two factors and satisfies $\gamma BA=C^*$ exactly. Thus, the effective fitted correction $C^*$ remains unchanged regardless of the chosen external forward scale $\gamma$. As in Eq.~\eqref{eq:deploy}, the deployed low-rank branch directly receives the quantized model's full-precision (BF16) input activations $X$ before dynamic activation quantization at that layer.

For row-wise batched inputs $X\in\R^{N\times d_{\mathrm{in}}}$, the factor dimensions are $A\in\R^{r\times d_{\mathrm{in}}}$ and $B\in\R^{d_{\mathrm{out}}\times r}$. Including the frozen auxiliary high-precision branch $B_\qt(\cdot)$ and shared bias $\bm b$, the general forward output at inference is
\begin{equation}
\begin{aligned}
 Y_{\qt+}={}&X_\qt W_\qt^{\mathsf T}+B_\qt(X)\\
            &+\gamma XA^{\mathsf T}B^{\mathsf T}+\bm 1\bm b^{\mathsf T}.
\end{aligned}
\label{eq:deploy-general}
\end{equation}
The additive correction $X(C^*)^{\mathsf T}=\gamma XA^{\mathsf T}B^{\mathsf T}$ agrees with the row-wise sample convention used during residual fitting. Omitting the unchanged bias and setting $B_\qt(X)=0$ in Eq.~\eqref{eq:deploy-general} recovers the compact deployment form in Eq.~\eqref{eq:deploy}.

\section{Equivalence of Ridge Fitting and Weighted Low-Rank Compression}
\label{app:optimization}
Given a fixed positive-definite diagonal channel-weighting matrix $D$, consider the weighted ridge objective
\begin{equation}
 \mathcal L_D(C)=\norm{(XC^{\mathsf T}-R)D}_F^2+\lambda\norm{DC}_F^2.
\label{eq:ridge_obj}
\end{equation}
The same positive diagonal channel weights $D$ scale both the reconstruction error and regularization terms through right or left multiplication. Without the rank constraint, differentiating and setting the gradient to zero allows $D$ to cancel from both sides of the normal equations. Thus, the unconstrained global minimizer of the weighted objective coincides with the standard unweighted dense ridge solution and satisfies
\begin{equation}
 (X^{\mathsf T}X+\lambda I)\Delta W^{\mathsf T}=X^{\mathsf T}R.
\end{equation}
Let $G=X^{\mathsf T}X$ denote the uncentered input Gram matrix, and take the Cholesky factorization $LL^{\mathsf T}=G+\lambda I$. Since $\lambda>0$, the lower-triangular factor $L$ is invertible. Completing the square around the unconstrained optimum $\Delta W$ yields
\begin{equation}
\begin{aligned}
 \mathcal L_D(C)-\mathcal L_D(\Delta W)
 &=\norm{D(C-\Delta W)L}_F^2\\
 &=\norm{DEX^{\mathsf T}}_F^2+\lambda\norm{DE}_F^2,
\end{aligned}
\label{eq:ridge_gap}
\end{equation}
where $E=C-\Delta W$ is the approximation error. Our two-stage procedure therefore retains the second-order input-activation metric in both dense fitting and low-rank compression. This fundamentally differs from a simple matrix approximation weighted only along output channels, which minimizes $\norm{DE}_F^2$: the latter ignores correlations in the input distribution $X$ and generally cannot guarantee prediction fidelity on the actual input activations.

Let $\Omega=\diag(w_1,\ldots,w_{d_{\mathrm{out}}})$ denote the pure sensitivity-weighting matrix. By Eq.~\eqref{eq:mild_metric}, the compression objective is a convex combination of uniform and sensitivity-weighted reconstruction errors:
\begin{equation}
 \norm{DEL}_F^2=(1-\rho)\norm{EL}_F^2
 +\rho\norm{\Omega^{1/2}EL}_F^2.
\label{eq:mixed_objective}
\end{equation}
Introduce the change of variables $Z=DCL$. Multiplication by invertible $D$ and $L$ on the left and right preserves matrix rank, so the rank-constrained weighted ridge problem is equivalent to a low-rank approximation under the standard Frobenius norm:
\begin{equation}
 \min_{\operatorname{rank}(Z)\leq r}\norm{Z-D\Delta W L}_F^2.
\end{equation}
By the Eckart--Young--Mirsky theorem, applying rank-$r$ truncated singular value decomposition (SVD) to $D\Delta W L$ and transforming back to the original coordinates gives the globally optimal closed-form solution $C^*=D^{-1}[D\Delta W L]_rL^{-1}$. Thus, the two computational steps in the main text, dense fitting followed by weighted decomposition, exactly solve the same rank-constrained weighted ridge objective~\eqref{eq:ridge_obj}: dense fitting determines the center $\Delta W$ of the quadratic objective, while weighted SVD imposes the rank constraint in the induced metric space. This global optimality is conditional on the collected fixed input activations $X$ and fixed diagonal metric $D$; it does not imply global optimality for downstream nonlinear attention or end-to-end video-generation metrics.

At recollection pass $p$, the new projection inputs $X_p$ and sensitivity metric $D_p$ are recomputed from trajectories generated with the preceding correction $C_{p-1}$. The residual-fitting target remains $R_p=F_\fp(X_p)-F_\qt(X_p)$, where $F_\qt$ is the frozen base quantized projection without any correction branch. Thus, $C_p$ estimates the \textbf{complete correction} relative to the base quantized projection under the updated input distribution, rather than a residual increment on top of $C_{p-1}$; parameter updates therefore replace $C_{p-1}$ directly with the newly fitted $C_p$. In this mechanism, the preceding correction supports the current fit indirectly by improving the generated trajectory distribution, avoiding the accumulation of fitting noise that incremental additions across passes could cause. With the underlying quantized backbone fully frozen, calibration bootstraps updates to both the input distribution and sensitivity statistics without relying on histories generated by a full-precision model.

\begin{figure*}[!tp]
\begin{minipage}{\textwidth}
\section{Calibration Algorithm}
\label{app:calibration-algorithm}
\begin{algorithm}[H]
\caption{\method: temporal response-aware K/V calibration with trajectory recollection}
\label{alg:calibration}
\small
\begin{algorithmic}[1]
\Require Frozen quantized model with K/V projections $F_\qt$, corresponding full-precision projections $F_\fp$, and 16 calibration cases $\mathcal D$.
\Require Per-projection correction rank $r=32$, passes $P=2$, mixture $\rho=0.25$, ridge multiplier $\eta=0.001$, and branch scale $\alpha=32$.
\Require Numerical floors $\varepsilon,\varepsilon_h,\varepsilon_d>0$; clipping bounds $s_{\min}=0.25$, $s_{\max}=4$.
\Ensure Calibrated K/V projections; quantization parameters and KV cache storage precision remain fixed.
\Statex \textit{Notation:} $\ell$ indexes corrected projections; $X\in\R^{N\times d_{\mathrm{in}}}$ stacks pre-quantizer inputs and $X_\qt$ their dequantized low-bit counterparts. $W_\fp,W_\qt$ are full-precision and dequantized low-bit weights; $B_\qt(X)$ is a frozen auxiliary branch, or zero when absent.
\State Set $C_\ell^{(0)}\gets 0$ for every corrected K/V projection $\ell$.
\For{$p=1,\ldots,P$}
 \Statex \hspace{\algorithmicindent}\textbf{1. Collect trajectories under the current correction.}
 \State Generate causal rollouts on $\mathcal D$ with batched projection outputs
 \State $Y_\ell\gets X_\qt W_{\qt,\ell}^{\mathsf T}+B_{\qt,\ell}(X)+X(C_\ell^{(p-1)})^{\mathsf T}+\bm 1\bm b_\ell^{\mathsf T}$, using each layer's current inputs $X$.
 \State Use the model's own preceding chunks as historical conditioning; collect aligned projection inputs and attention reads.
 \For{each K/V projection $\ell$; suppress $\ell$ and $p$ in the fitting quantities below}
  \Statex \hspace{\algorithmicindent}\hspace{\algorithmicindent}\textbf{2. Fit the full-precision residual relative to the frozen base.}
  \State On shared inputs (bias cancels), $R\gets F_\fp(X)-F_\qt(X)=XW_\fp^{\mathsf T}-X_\qt W_\qt^{\mathsf T}-B_\qt(X)$.
  \State $G\gets X^{\mathsf T}X,\qquad \lambda\gets\eta\max\!\left(\operatorname{tr}(G)/d_{\mathrm{in}},\varepsilon\right)$.
  \State Solve $\displaystyle \min_M\;\norm{XM^{\mathsf T}-R}_F^2+\lambda\norm{M}_F^2$ by the closed-form ridge fit:
  \State $\displaystyle \Delta W\gets\left[(G+\lambda I)^{-1}X^{\mathsf T}R\right]^{\mathsf T}$.
  \Statex \hspace{\algorithmicindent}\hspace{\algorithmicindent}\textbf{3. Measure causal attention sensitivity, head by head.}
  \State For an attention head of dimension $d$ in chunk $c$, let $\mathcal H_c$ index historical tokens and $\mathcal Q_c$ the sampled denoising queries.
  \State For each collected query $i$, use all causally visible tokens $\mathcal A_i$ to obtain attention probabilities and outputs:
  \State $\displaystyle \beta\gets d^{-1/2},\qquad p_{ij}\gets\frac{\exp(\beta q_i^{\mathsf T}k_j)}{\sum_{l\in\mathcal A_i}\exp(\beta q_i^{\mathsf T}k_l)},\qquad o_i\gets\sum_{j\in\mathcal A_i}p_{ij}v_j$; set $p_{ij}=0$ for masked tokens.
  \State At fixed queries, $\displaystyle \frac{\partial o_i}{\partial v_{j,t}}=p_{ij}e_t,\qquad \frac{\partial o_i}{\partial k_{j,t}}=\beta p_{ij}q_{i,t}(v_j-o_i)$ for $j\in\mathcal H_c$; $e_t$ is the channel basis vector.
  \State Accumulate squared derivative norms over all collected sequences and reads:
  \State $\displaystyle h_t^V\gets\sum_c\sum_{i\in\mathcal Q_c}\sum_{j\in\mathcal H_c}p_{ij}^2,\qquad h_t^K\gets\beta^2\sum_c\sum_{i\in\mathcal Q_c}q_{i,t}^2\sum_{j\in\mathcal H_c}p_{ij}^2\norm{v_j-o_i}_2^2$.
  \State For keys, $\bar h_u\gets(h^K_{2u-1}+h^K_{2u})/2,\qquad (h^K_{2u-1},h^K_{2u})\gets(\bar h_u,\bar h_u)$ for each RoPE pair $u$.
  \State Concatenate head scores in projection order; choose $h_t=h_t^K$ for a key projection and $h_t=h_t^V$ for a value projection.
  \Statex \hspace{\algorithmicindent}\hspace{\algorithmicindent}\textbf{4. Normalize sensitivity and blend it with uniform reconstruction.}
  \State $\displaystyle a_t\gets\sqrt{\max(h_t,\varepsilon_h)},\qquad s_t\gets\clip\!\left(\frac{a_t}{\max(\operatorname{mean}_u a_u,\varepsilon_d)},s_{\min},s_{\max}\right)$.
  \State $\displaystyle w_t\gets\frac{s_t^2}{\operatorname{mean}_u s_u^2},\qquad d_t\gets\sqrt{(1-\rho)+\rho w_t},\qquad D\gets\diag(d_1,\ldots,d_{d_{\mathrm{out}}})$.
  \Statex \hspace{\algorithmicindent}\hspace{\algorithmicindent}Means are over the current projection's output channels; $d_t^2=0.75+0.25w_t$ for the default mixture.
  \Statex \hspace{\algorithmicindent}\hspace{\algorithmicindent}\textbf{5. Compress with input and sensitivity weighting.}
  \State Compute $L$ by Cholesky factorization: $LL^{\mathsf T}=G+\lambda I$.
  \State $\displaystyle C^*\gets\arg\min_{\operatorname{rank}(C)\leq r}\left[\norm{D(C-\Delta W)X^{\mathsf T}}_F^2+\lambda\norm{D(C-\Delta W)}_F^2\right]=D^{-1}[D\Delta W L]_rL^{-1}$.
  \State Factorize $[D\Delta W L]_r=U_r\Sigma_rV_r^{\mathsf T}$ and set $\gamma\gets\alpha/r$; $[\cdot]_r$ denotes truncated SVD.
  \State $\displaystyle A_\ell^{(p)}\gets\Sigma_r^{1/2}V_r^{\mathsf T}L^{-1},\qquad B_\ell^{(p)}\gets\gamma^{-1}D^{-1}U_r\Sigma_r^{1/2},\qquad C_\ell^{(p)}\gets\gamma B_\ell^{(p)}A_\ell^{(p)}=C^*$.
 \EndFor
 \State Replace all previous corrections by $\{C_\ell^{(p)}\}_\ell$ before the next rollout; corrections are not accumulated across passes.
\EndFor
\State \Return Batched projection outputs for teacher-free causal inference:
\State $\displaystyle Y_{\qt+,\ell}=X_\qt W_{\qt,\ell}^{\mathsf T}+B_{\qt,\ell}(X)+\gamma X(A_\ell^{(P)})^{\mathsf T}(B_\ell^{(P)})^{\mathsf T}+\bm 1\bm b_\ell^{\mathsf T}$.
\Statex \textit{Scope:} This is the additive formulation. For SVDQuant, fitting and sensitivity weighting are integrated into calibration of its native low-rank component while the quantized residual remains fixed.
\end{algorithmic}
\end{algorithm}
\end{minipage}
\end{figure*}
\clearpage

\section{Calibration and Evaluation Protocol}
\label{app:implementation}
To ensure that the limited calibration set covers diverse spatiotemporal generation trajectories, we select calibration samples from existing public datasets~\cite{ying2026wbench,wang2026spatialvid,zhou2026worldmembench}. We first run full-precision models to generate candidate trajectories, extract normalized hidden-activation descriptors, and compute pairwise cosine distances. We then apply greedy $k$-center selection for diversity: the sample nearest the centroid of all candidate features initializes the selected set, and each iteration adds the candidate with the largest minimum distance to the current set, following farthest-point sampling. Once the calibration samples are selected, the quantized model generates autoregressive trajectories for residual fitting at each K/V projection. Between calibration passes, recollection updates these trajectories using the previously corrected quantized model, while the underlying base quantized weights remain frozen.

All reported quantitative experiments use 16 calibration samples. Unless varied in the corresponding ablation, the rank is $r=32$ for each K/V projection, the number of calibration passes is $P=2$, and the prior mixture coefficient is $\rho=0.25$. The defaults for $P$ and $\rho$ were selected based on WBench performance; their ablations therefore characterize sensitivity and parameter selection on the target benchmark rather than independent cross-dataset validation. For operators with dynamic activation quantization, whose scales depend on the current inputs, we collect pre-quantizer inputs $X$ and base quantized outputs together in exactly the same calibration context to ensure consistent error statistics.

\paragraph{Calibration hardware and time cost.}
Table~\ref{tab:calibration-configuration} summarizes the default calibration hyperparameters for the four evaluated models and the measured time required for two complete calibration passes ($P=2$). Generation and recollection of the 16 calibration trajectories are parallelized across eight NVIDIA H20 GPUs, while the subsequent matrix decomposition and low-rank fitting computations run serially on a single H20 GPU. The reported total time covers the entire end-to-end process, including multi-GPU trajectory generation and recollection as well as the single-GPU closed-form solve.

\begin{table*}[!t]
\centering
\caption{\textbf{WBench results with six-bit activations (W4A6).}}
\label{tab:activation-precision}
\footnotesize\setlength{\tabcolsep}{2pt}
\renewcommand{\arraystretch}{1.06}
\begin{tabularx}{\textwidth}{@{}lc*{9}{>{\centering\arraybackslash}X}@{}}
\toprule
\multirow{2}{*}{Method} & \multirow{2}{*}{\shortstack{Bits\\(W/A)}} & \multicolumn{4}{c}{VBench} & \multicolumn{5}{c}{WBench}\\
\cmidrule(lr){3-6}\cmidrule(lr){7-11}
 & & Aest.$\uparrow$ & Image$\uparrow$ & Subj.$\uparrow$ & Backgr.$\uparrow$ & HPSv3$\uparrow$ & Spatial$\uparrow$ & Plaus.$\uparrow$ & Geom.$\uparrow$ & Nav.$\uparrow$\\
\midrule
\modelband{11}{\textbf{HY-World 1.5}}
\midrule
BF16 & 16/16 & 62.65 & 68.79 & 89.44 & 91.94 & 65.79 & 78.79 & 57.96 & 93.17 & 79.60\\
\midrule
GPTQ & 4/6 & 62.11 & 65.54 & 88.45 & 90.20 & 57.37 & 75.87 & 56.47 & 93.46 & 76.55\\
\rowcolor{methodshade}
\quad + Ours & 4/6 & \textbf{62.42} & \textbf{67.12} & \textbf{89.23} & \textbf{91.26} & \textbf{61.16} & \textbf{78.08} & \textbf{57.33} & \textbf{93.62} & \textbf{77.08}\\
TurboBoA & 4/6 & 61.45 & 62.39 & 87.21 & 89.80 & 52.86 & 75.20 & 56.45 & \textbf{94.24} & 77.47\\
\rowcolor{methodshade}
\quad + Ours & 4/6 & \textbf{62.78} & \textbf{65.87} & \textbf{88.25} & \textbf{91.23} & \textbf{59.75} & \textbf{77.60} & \textbf{57.57} & 93.91 & \textbf{78.29}\\
SVDQuant$^{\dagger}$ & 4/6 & 62.86 & 67.99 & 89.25 & \textbf{92.03} & 63.89 & 79.19 & \textbf{58.02} & 93.61 & 78.78\\
\rowcolor{methodshade}
\quad + Ours & 4/6 & \textbf{63.19} & \textbf{68.01} & \textbf{89.59} & 91.99 & \textbf{64.09} & \textbf{79.42} & 57.75 & \textbf{93.83} & \textbf{79.08}\\
DVD-Quant & 4/6 & 62.07 & 66.34 & 88.89 & 91.19 & 61.47 & 75.40 & 57.38 & 93.50 & 76.20\\
\rowcolor{methodshade}
\quad + Ours & 4/6 & \textbf{62.13} & \textbf{66.94} & \textbf{89.29} & \textbf{91.61} & \textbf{63.05} & \textbf{75.74} & \textbf{57.66} & \textbf{93.87} & \textbf{76.73}\\
\midrule
\modelband{11}{\textbf{LingBot-World 2.0 1.3B}}
\midrule
BF16 & 16/16 & 63.02 & 65.97 & 88.14 & 93.19 & 69.26 & 82.93 & 61.41 & 92.98 & 65.85\\
\midrule
GPTQ & 4/6 & 61.57 & 63.51 & 86.03 & 92.18 & 62.91 & 80.83 & 60.36 & 93.01 & \textbf{66.06}\\
\rowcolor{methodshade}
\quad + Ours & 4/6 & \textbf{61.80} & \textbf{64.17} & \textbf{86.56} & \textbf{92.35} & \textbf{64.07} & \textbf{81.05} & \textbf{60.38} & \textbf{93.20} & 65.81\\
TurboBoA & 4/6 & 63.21 & 63.64 & 87.97 & 92.98 & 65.62 & 82.62 & 61.66 & 93.89 & 66.15\\
\rowcolor{methodshade}
\quad + Ours & 4/6 & \textbf{63.25} & \textbf{64.23} & \textbf{88.07} & \textbf{93.07} & \textbf{66.43} & \textbf{83.13} & \textbf{61.76} & \textbf{93.94} & \textbf{66.23}\\
SVDQuant$^{\dagger}$ & 4/6 & \textbf{62.69} & 65.21 & 87.26 & 92.85 & 67.47 & 81.53 & 61.19 & 92.82 & 65.02\\
\rowcolor{methodshade}
\quad + Ours & 4/6 & 62.65 & \textbf{65.40} & \textbf{87.36} & \textbf{92.94} & \textbf{67.60} & \textbf{81.81} & \textbf{61.22} & \textbf{92.94} & \textbf{65.08}\\
DVD-Quant & 4/6 & 62.10 & 65.21 & \textbf{87.32} & 92.64 & 66.65 & 81.36 & \textbf{60.95} & 93.15 & 65.09\\
\rowcolor{methodshade}
\quad + Ours & 4/6 & \textbf{62.31} & \textbf{65.32} & 86.97 & \textbf{92.81} & \textbf{66.93} & \textbf{81.64} & 60.93 & \textbf{93.26} & \textbf{65.76}\\
\bottomrule
\end{tabularx}
\par\vspace{2pt}
\begin{minipage}{\textwidth}
\footnotesize
$\dagger$~For SVDQuant, the corresponding + Ours rows integrate \method{} into calibration of its native low-rank component, with quantization parameters fixed.
\end{minipage}
\end{table*}

\paragraph{Evaluation metrics.}
We focus on visual quality and temporal and spatial consistency, with visual plausibility and navigation control serving as supplementary measures of higher-level behavior. These external metrics do not enter the offline calibration loss, which depends only on local K/V projection residuals and analytical causal attention sensitivity. In the result tables, \textbf{Aest.} and \textbf{Image} denote aesthetic and imaging quality; \textbf{Subj.}, \textbf{Backgr.}, and \textbf{Spatial} denote subject, background, and spatial consistency; and \textbf{Plaus.}, \textbf{Geom.}, and \textbf{Nav.} denote visual plausibility, geometric consistency, and navigation trajectory accuracy. To assess degradation toward the end of long videos, tail imaging quality (\textbf{Image$_{\mathrm{tail}}$}) uses the same MUSIQ quality model as the full-video \textbf{Image} metric but evaluates only the final 3\,s of each generated video, averaging over all evaluation samples. It captures absolute quality at the end of each model's generation horizon and complements the full-video average measured by \textbf{Image}. All metrics are computed within the WBench evaluation framework; conditional metrics are aggregated over their applicable evaluation subsets according to the benchmark protocol.

\begin{table*}[!t]
\centering
\caption{\textbf{Additional generalization results.} SVDQuant and DVD-Quant on Matrix-Game 2.0 and LingBot-World 2.0 14B at W3A8 and W4A8.}
\label{tab:generalization-additional}
\footnotesize\setlength{\tabcolsep}{1.5pt}
\renewcommand{\arraystretch}{1.06}
\begin{tabularx}{\textwidth}{@{}lc*{10}{>{\centering\arraybackslash}X}@{}}
\toprule
\multirow{2}{*}{Method} & \multirow{2}{*}{\shortstack{Bits\\(W/A)}} & \multicolumn{5}{c}{VBench-derived} & \multicolumn{5}{c}{WBench}\\
\cmidrule(lr){3-7}\cmidrule(lr){8-12}
 & & Aest.$\uparrow$ & Image$\uparrow$ & Image$_{\mathrm{tail}}$$\uparrow$ & Subj.$\uparrow$ & Backgr.$\uparrow$ & HPSv3$\uparrow$ & Spatial$\uparrow$ & Plaus.$\uparrow$ & Geom.$\uparrow$ & Nav.$\uparrow$\\
\midrule
\modelband{12}{\matrixgamesetting}
\midrule
BF16 & 16/16 & 55.76 & 60.39 & 58.82 & 83.24 & 88.49 & 46.78 & 76.09 & 56.32 & 87.70 & 78.16\\
\midrule
SVDQuant$^{\dagger}$ & 3/8 & 51.81 & 57.84 & 54.38 & 81.98 & 87.19 & 37.01 & \textbf{72.17} & 53.98 & 88.24 & 79.32\\
\rowcolor{methodshade}
\quad + Ours & 3/8 & \textbf{52.57} & \textbf{58.27} & \textbf{55.46} & \textbf{82.32} & \textbf{87.49} & \textbf{38.83} & 72.14 & \textbf{54.28} & \textbf{89.48} & \textbf{79.56}\\
DVD-Quant & 3/8 & 55.46 & 59.47 & 56.11 & 85.22 & 89.37 & 45.47 & 73.32 & 55.16 & 91.35 & 67.98\\
\rowcolor{methodshade}
\quad + Ours & 3/8 & \textbf{56.67} & \textbf{60.55} & \textbf{57.55} & \textbf{86.63} & \textbf{90.08} & \textbf{48.54} & \textbf{74.89} & \textbf{55.76} & \textbf{92.79} & \textbf{69.52}\\
\midrule
SVDQuant$^{\dagger}$ & 4/8 & 55.65 & 60.31 & 58.93 & 83.39 & 88.51 & 46.15 & 75.82 & 56.12 & \textbf{88.70} & 78.24\\
\rowcolor{methodshade}
\quad + Ours & 4/8 & \textbf{55.96} & \textbf{60.35} & \textbf{58.99} & \textbf{83.47} & \textbf{88.53} & \textbf{46.59} & \textbf{76.04} & \textbf{56.24} & 88.52 & \textbf{78.74}\\
DVD-Quant & 4/8 & 56.87 & 60.47 & 58.52 & 82.93 & 89.32 & 48.31 & 76.10 & 55.64 & 89.42 & 74.28\\
\rowcolor{methodshade}
\quad + Ours & 4/8 & \textbf{57.04} & \textbf{60.85} & \textbf{58.80} & \textbf{83.26} & \textbf{89.33} & \textbf{48.76} & \textbf{76.21} & \textbf{55.77} & \textbf{90.38} & \textbf{74.80}\\
\midrule
\modelband{12}{\lingbotlargesetting}
\midrule
BF16 & 16/16 & 60.93 & 67.54 & 67.12 & 87.88 & 91.00 & 70.05 & 83.74 & 60.58 & 85.61 & 84.48\\
\midrule
SVDQuant$^{\dagger}$ & 3/8 & 60.51 & 66.31 & 65.66 & 87.37 & 91.16 & 68.26 & \textbf{83.98} & \textbf{61.25} & 88.22 & 84.19\\
\rowcolor{methodshade}
\quad + Ours & 3/8 & \textbf{60.77} & \textbf{66.43} & \textbf{66.05} & \textbf{87.66} & \textbf{91.34} & \textbf{68.59} & 83.75 & 61.18 & \textbf{88.45} & \textbf{84.38}\\
DVD-Quant & 3/8 & 60.70 & 66.09 & 65.08 & 88.09 & 91.03 & 68.79 & \textbf{83.29} & 61.32 & 87.69 & 84.41\\
\rowcolor{methodshade}
\quad + Ours & 3/8 & \textbf{60.96} & \textbf{66.19} & 65.08 & \textbf{88.28} & \textbf{91.06} & \textbf{69.16} & 83.28 & \textbf{61.37} & \textbf{88.35} & \textbf{84.48}\\
\midrule
SVDQuant$^{\dagger}$ & 4/8 & 60.95 & 67.06 & 66.53 & 87.89 & 91.14 & 69.79 & 83.93 & 60.73 & \textbf{86.98} & 84.35\\
\rowcolor{methodshade}
\quad + Ours & 4/8 & 60.95 & \textbf{67.12} & 66.53 & \textbf{87.92} & 91.14 & \textbf{69.84} & \textbf{84.16} & \textbf{60.83} & 86.92 & \textbf{84.86}\\
DVD-Quant & 4/8 & 60.74 & 67.10 & 66.36 & 87.58 & 90.96 & 69.15 & 82.90 & 60.77 & 87.02 & 84.18\\
\rowcolor{methodshade}
\quad + Ours & 4/8 & \textbf{61.01} & \textbf{67.21} & \textbf{66.46} & \textbf{88.10} & \textbf{91.20} & \textbf{69.75} & \textbf{83.86} & \textbf{60.80} & \textbf{87.23} & \textbf{84.84}\\
\bottomrule
\end{tabularx}
\par\vspace{2pt}
\begin{minipage}{\textwidth}
\footnotesize
$\dagger$~For SVDQuant, the corresponding + Ours rows integrate \method{} into calibration of its native low-rank component, with quantization parameters fixed.
\end{minipage}
\end{table*}

\section{Lower-Bit Activation Quantization}
\label{app:activation-precision}
Table~\ref{tab:activation-precision} extends the primary evaluation to the more challenging six-bit activation setting (W4A6), covering both primary backbone models and all four base quantizers. It reports the same nine full-video quality, consistency, and navigation metrics as Table~\ref{tab:primary-results}. Across all configurations, \method{} achieves a mean imaging-quality gain of 0.90 points, demonstrating robust recovery of generated-video quality even under lower-precision activation quantization.

\section{Additional Generalization Results}
\label{app:generalization-additional}
Complementing Table~\ref{tab:generalization}, Table~\ref{tab:generalization-additional} reports complete results for Matrix-Game 2.0 and LingBot-World 2.0 14B with SVDQuant and DVD-Quant at W3A8 and W4A8. Together with the GPTQ and TurboBoA experiments in the main text, these tables provide comprehensive generalization evaluation across two large backbone models and four mainstream backbone quantizers. All experiments use the same calibration budget of 16 samples, $P=2$, and $\rho=0.25$, with full-history KV caching at inference and identical generation hyperparameters for all variants of the same backbone.

These results should be interpreted in light of the optimization target: \method{} reconstructs and aligns local K/V projection outputs with the full-precision BF16 model, rather than directly optimizing downstream benchmark scores as a black-box objective. When a quantized baseline happens to score above the BF16 reference on a particular metric, closer alignment with full-precision features need not further increase that score. For example, on LingBot-World 2.0 14B with SVDQuant W3A8, spatial consistency changes from 83.98 to 83.75 after applying \method{}, closely approaching the BF16 reference score of 83.74. Although aggregate scalar metrics alone cannot establish the underlying cause, this observation is highly consistent with calibration toward the full-precision reference. BF16 serves as a \textbf{reference anchor for behavioral alignment}, rather than a theoretical ceiling for all heuristic evaluation metrics. Likewise, higher geometric-consistency or navigation scores do not directly imply greater fidelity to the full-precision generation distribution. We therefore distinguish benchmark score changes from recovery of full-precision feature fidelity and do not rely on individual increases or decreases in supplementary behavioral metrics such as navigation to support the central claim of visual-quality and temporal-stability recovery.

\begin{table}[!ht]
\centering
\caption{\textbf{Calibration protocol ablations on HY-World 1.5 (GPTQ W3A8).} All settings use 16 cases and rank 32. FP/Q denotes full-precision/quantized histories. Shading marks defaults; bold marks ablation maxima.}
\label{tab:calibration-protocol-ablations}
\scriptsize
\setlength{\tabcolsep}{1.5pt}
\renewcommand{\arraystretch}{1.06}
\begin{tabularx}{\linewidth}{@{}l*{2}{>{\hsize=.94\hsize\centering\arraybackslash}X}>{\hsize=1.24\hsize\centering\arraybackslash}X*{2}{>{\hsize=.94\hsize\centering\arraybackslash}X}@{}}
\toprule
Setting & Aest.$\uparrow$ & Image$\uparrow$ & Image$_{\mathrm{tail}}$$\uparrow$ & Subj.$\uparrow$ & Backgr.$\uparrow$\\
\midrule
\multicolumn{6}{@{}l}{\textit{(a) Calibration passes $P$}}\\
$1$ & 48.41 & 51.00 & 40.60 & 84.39 & 84.87\\
\rowcolor{methodshade}
$2$ & \textbf{50.21} & \textbf{51.73} & \textbf{41.37} & \textbf{85.17} & \textbf{85.64}\\
$4$ & 49.74 & 51.50 & 40.30 & 84.87 & 85.48\\
\midrule
\multicolumn{6}{@{}l}{\textit{(b) Historical conditioning source}}\\
FP & 48.52 & 51.13 & 40.39 & 84.13 & 84.79\\
\rowcolor{methodshade}
Q & \textbf{50.21} & \textbf{51.73} & \textbf{41.37} & \textbf{85.17} & \textbf{85.64}\\
\bottomrule
\end{tabularx}
\end{table}

\section{Additional Ablation Experiments}
\label{app:additional-ablations}
Using HY-World 1.5 with GPTQ W3A8, we further investigate the number of calibration passes $P$ and the source of calibration trajectories. Each comparison uses 16 calibration samples and varies only one setting.

\paragraph{Number of calibration passes $P$.}
As shown in Table~\ref{tab:calibration-protocol-ablations}(a), at fixed $\rho=0.25$, one trajectory recollection and refit ($P=2$) yields substantial improvements over a single calibration pass ($P=1$) across all evaluation dimensions. Increasing to $P=4$ leads to saturation without further performance gains. This supports the default of two passes ($P=2$), which provides the best balance between generation-quality recovery and offline calibration time. Recollection updates the calibration input-feature distribution rather than directly performing gradient optimization of downstream evaluation metrics, so increasing the number of passes indefinitely does not imply monotonically improving generation quality.

\paragraph{Source of calibration trajectories.}
Table~\ref{tab:calibration-protocol-ablations}(b) compares calibration inputs collected along full-precision (FP) generation histories with those collected along the quantized model's own (Q) histories, using identical fitting algorithms. Both settings use local full-precision K/V projection outputs as supervision during fitting and autoregressively condition on their own generated histories during evaluation. Calibration on quantized trajectories outperforms calibration on full-precision trajectories across all metrics. This strongly supports the central insight that matching the historical-context distribution observed during offline calibration to the actual degraded conditioning at inference is essential for suppressing autoregressive error accumulation.

\begin{table*}[!t]
\centering
\caption{\textbf{Stage and kernel profiling on RTX 5880 Ada (48\,GiB).} Both models use the single-GPU runtime, seed 42, full-history KV caching, and a persistent compiler cache, with redundant T5 weight copy-back removed. HY-World 1.5 generates 77 frames at $832\times480$; Matrix-Game 2.0 generates 81 at $640\times352$ (width $\times$ height).}
\label{tab:stage-kernel-breakdown}
\footnotesize
\setlength{\tabcolsep}{5pt}
\renewcommand{\arraystretch}{1.13}
\begin{tabular*}{\textwidth}{@{\extracolsep{\fill}}lcccc@{}}
\toprule
 & \multicolumn{2}{c}{\textbf{HY-World 1.5} ($832\times480$)} & \multicolumn{2}{c}{\textbf{Matrix-Game 2.0} ($640\times352$)} \\
\cmidrule(lr){2-3}\cmidrule(lr){4-5}
Component & BF16 & GPTQ W4A8 & BF16 & GPTQ W4A8 \\
\midrule
\multicolumn{5}{@{}l}{\textit{(a) End-to-end stage wall-time occupancy (s, share of clip wall time)}} \\
Denoiser / DiT (incl.\ KV update) & 7.781 (53.1\%) & 5.456 (44.2\%) & 4.267 (49.6\%) & 3.304 (44.2\%) \\
Causal 3D VAE decode & 6.040 (41.2\%) & 5.958 (48.3\%) & 2.556 (29.7\%) & 2.435 (32.6\%) \\
Causal 3D VAE encode & 0.018 (0.1\%) & 0.017 (0.1\%) & 1.564 (18.2\%) & 1.533 (20.5\%) \\
Conditioning (T5 offload+compute / image enc.) & 0.591 (4.0\%) & 0.609 (4.9\%) & 0.012 (0.1\%) & 0.012 (0.2\%) \\
Other CPU / pipeline & 0.219 (1.5\%) & 0.300 (2.4\%) & 0.195 (2.3\%) & 0.195 (2.6\%) \\
\midrule
Total profiled clip wall time & 14.649 (100\%) & 12.340 (100\%) & 8.594 (100\%) & 7.480 (100\%) \\
\midrule
\multicolumn{5}{@{}l}{\textit{(b) Denoiser internal physical GPU kernel time (s, share of denoiser GPU time)}} \\
Linear projection GEMM & 3.326 (43.0\%) & 1.506 (27.7\%) & 1.470 (34.7\%) & 0.768 (24.3\%) \\
Linear input quantize / pack & \NA & 0.214 (3.9\%) & \NA & 0.199 (6.3\%) \\
Attention (incl.\ input quant.) & 1.298 (16.8\%) & 0.982 (18.1\%) & 1.651 (39.0\%) & 1.267 (40.1\%) \\
Copy / concat / layout & 1.657 (21.4\%) & 1.550 (28.5\%) & 0.491 (11.6\%) & 0.433 (13.7\%) \\
Elementwise / reduction / norm / other & 1.460 (18.9\%) & 1.182 (21.8\%) & 0.619 (14.6\%) & 0.493 (15.6\%) \\
\midrule
Total denoiser GPU kernel time & 7.740 (100\%) & 5.433 (100\%) & 4.230 (100\%) & 3.160 (100\%) \\
\bottomrule
\end{tabular*}
\par\smallskip
\begin{minipage}{\textwidth}
\scriptsize
Part~(a) averages three CUDA-event runs (within $2.9\%$--$3.4\%$ of uninstrumented medians, with identical output tensors). Part~(b) attributes physical GPU kernel, memcpy, and memset intervals within the denoiser without double-counting nested ranges; for HY-World 1.5, the final row includes $0.326$\,s (BF16) and $0.241$\,s (GPTQ) of non-linear matmuls.
\end{minipage}
\end{table*}

\section{Efficiency Protocol and Runtime Optimization}
\label{app:efficiency-costs}
Table~\ref{tab:inference-efficiency} reports deployment measurements (single-GPU, except four-GPU LingBot-World 2.0 14B; Sec.~\ref{app:four-gpu-scaling}) under our unified training-free optimized runtime for BF16, GPTQ W4A8, and GPTQ W4A8 with \method{} across all four models. Checkpoint storage, model-resident memory, and peak memory are reported in GiB, and latency in seconds per generated video (median over 5 measured runs after 5 warmups under a warm CUDA caching allocator on seed 42, excluding model loading and MP4 export). Model-resident memory deduplicates resident CUDA parameter and buffer storages excluding the KV cache and runtime activations, whereas peak memory in Table~\ref{tab:inference-efficiency} reports maximum PyTorch CUDA allocated memory across warmup and measured generations. Each model uses the same fixed RTX 5880 Ada device(s) for all three variants; reductions use unrounded measurements relative to BF16.

The efficiency protocol uses approximately 5-second videos at 16\,fps and full-history KV caching for all three variants: K/V states from all preceding latent chunks are retained in BF16 without KV cache truncation. Resolution is $832\times480$ (width $\times$ height; 77 frames across 5 chunks) for the LingBot-World 2.0 models and HY-World 1.5, and $640\times352$ (81 frames) for Matrix-Game 2.0. This matches the cache policy of the quality evaluation in Sec.~\ref{sec:experiments}; efficiency measurements use a common 5-second horizon across models, while quality results retain the model-specific horizons reported in the main tables. Latency covers end-to-end video generation with the calibrated model; correction fitting is performed offline. For LingBot-World 2.0 14B on one GPU, BF16 runs out of memory during initial full-KV allocation on 48\,GiB, whereas both quantized variants complete all warmup and measured trials within capacity (41.52\,GiB and 41.56\,GiB PyTorch allocated peaks; worst sampled NVML process lifetime peak 47.05\,GiB including untimed validation). These results apply to the tested RTX 5880 Ada workstation GPU; deployment feasibility and real-time performance on lower-memory consumer GPUs have not been evaluated.

\subsection{Stage and Kernel Attribution}
\label{app:stage-breakdown}
To examine why single-GPU W4A8 quantization yields $6.67\%$--$16.90\%$ end-to-end latency reductions in Table~\ref{tab:inference-efficiency} despite low-bit integer linear execution, we profile HY-World 1.5 (77 frames across 5 latent chunks at $832\times480$) and Matrix-Game 2.0 (81 frames at $640\times352$) on an RTX 5880 Ada GPU (PyTorch 2.5.1+cu121, cuDNN 9.1, seed 42, full-history KV caching, persistent disk compilation cache, excluding model loading and MP4 export). In GPTQ W4A8, quantized linear layers execute low-bit integer kernels rather than weight-only dequantization: all 330 quantized linear projections in HY-World 1.5 and 405 of 435 in Matrix-Game 2.0 dispatch to Humming~\cite{humming2026} W4A8 kernels (with 30 Nunchaku~\cite{li2024svdquant} fallback projections in Matrix-Game 2.0), while HY-World 1.5 uses SageAttention~\cite{zhang2025sageattention}.

Table~\ref{tab:stage-kernel-breakdown} separates clip-level stage occupancy from physical GPU kernel execution inside the denoiser (profiled after removing redundant post-encoding T5 weight copy-back on HY-World 1.5). Within the denoiser (Table~\ref{tab:stage-kernel-breakdown}(b)), GPTQ W4A8 reduces linear projection GEMM time from $3.326$\,s to $1.506$\,s ($2.21\times$) on HY-World 1.5 and from $1.470$\,s to $0.768$\,s ($1.91\times$) on Matrix-Game 2.0; including W4A8 activation quantization and bit-packing ($0.214$\,s and $0.199$\,s), net quantized linear execution still achieves $1.93\times$ and $1.52\times$ speedups, lowering total denoiser GPU time by $29.8\%$ and $25.3\%$. However, linear GEMMs represent only $27.7\%$ and $24.3\%$ of quantized denoiser GPU time: copy, concatenation, and layout kernels account for $28.5\%$ ($1.550$\,s) on HY-World 1.5, and attention accounts for $40.1\%$ ($1.267$\,s) on Matrix-Game 2.0. Across the full request (Table~\ref{tab:stage-kernel-breakdown}(a)), quantizing the DiT reduces the denoiser's share of single-GPU wall time from $53.1\%$ to $44.2\%$ on HY-World 1.5 and from $49.6\%$ to $44.2\%$ on Matrix-Game 2.0. Unquantized peripheral stages account for the remaining $55.8\%$, led by causal 3D VAE decoding ($48.3\%$, $\sim\!75\%$ 3D convolutions) and T5 conditioning ($4.9\%$) on HY-World 1.5, and by causal 3D VAE decoding ($32.6\%$) plus encoding ($20.5\%$) on Matrix-Game 2.0. Three-run CUDA-event stage profiling on LingBot-World 2.0 1.3B shows an even larger peripheral share: GPTQ W4A8 lowers DiT occupancy from $10.72$\,s ($41.1\%$) to $8.90$\,s ($36.3\%$), while unquantized causal VAE decoding ($8.85$\,s, $36.1\%$), VAE encoding ($4.87$\,s, $19.8\%$), and CPU T5 conditioning ($1.79$\,s, $7.3\%$) together consume $63.7\%$ of single-GPU clip latency.

\begin{table*}[!t]
\centering
\caption{\textbf{Single- and dual-GPU runtime on RTX 5880 Ada (48\,GiB per GPU).} Latencies are medians of five runs after five warmups with a warm allocator, excluding model loading and MP4 export. Blue parentheses show reductions from 1-GPU Opt.\ to 2-GPU Async.}
\label{tab:system-optimization}
\scriptsize
\setlength{\tabcolsep}{2.2pt}
\renewcommand{\arraystretch}{1.15}
\begin{tabular*}{\textwidth}{@{\extracolsep{\fill}}lccccccccc@{}}
\toprule
Configuration & \shortstack{1-GPU\\Opt.\ (s)$\downarrow$} & \shortstack{2-GPU\\Sync (s)$\downarrow$} & \shortstack{2-GPU\\Async (s)$\downarrow$} & \shortstack{Async\\FPS$\uparrow$} & \shortstack{1-GPU Peak\\Alloc/Res/Proc} & \shortstack{Async Gen.\ GPU\\Alloc/Res/Proc} & \shortstack{Async Dec.\ GPU\\Alloc/Res/Proc} & \shortstack{GPU$\cdot$s/frame\\1-GPU$\to$Async} & \shortstack{Pixel\\RMSE} \\
\midrule
\modelband{10}{\textbf{LingBot-World 2.0 1.3B} ($832\times480$, 77 frames, 5 chunks, full-history KV)}
BF16 (seed 42) & 26.56 & 25.26 & 22.20 {\color{blue}($-16.4\%$)} & 3.47 & 16.88/19.47/19.87 & 9.94/12.00/12.40 & 7.86/11.73/12.14 & $0.345\to0.577$ & $9.04\times10^{-5}$ \\
GPTQ W4A8 (seed 42) & 24.79 & 23.63 & 20.24 {\color{blue}($-18.4\%$)} & 3.81 & 14.58/17.34/17.73 & 7.59/10.33/10.73 & 7.86/11.73/12.14 & $0.322\to0.526$ & $9.85\times10^{-5}$ \\
GPTQ W4A8 (seed 43) & 24.89 & 23.55 & 20.43 {\color{blue}($-17.9\%$)} & 3.77 & 14.57/16.97/17.37 & 7.59/10.33/10.73 & 7.86/11.73/12.14 & $0.323\to0.531$ & $8.43\times10^{-5}$ \\
\rowcolor{methodshade}
\quad + Ours (seed 42) & 25.30 & 23.93 & 20.37 {\color{blue}($-19.5\%$)} & 3.78 & 14.59/17.35/17.75 & 7.61/10.34/10.74 & 7.86/11.73/12.14 & $0.329\to0.529$ & $1.00\times10^{-4}$ \\
\midrule
\modelband{10}{\textbf{LingBot-World 2.0 14B} ($832\times480$, 77 frames, 5 chunks, full-history KV)}
BF16 (seed 42) & OOM & OOM & OOM & \NA & \NA & \NA & \NA & \NA & \NA \\
GPTQ W4A8 (seed 42) & 68.55 & 67.09 & 64.06 {\color{blue}($-6.6\%$)} & 1.20 & 41.52/45.51/45.91 & 36.47/40.75/41.15 & 7.86/11.73/12.14 & $0.890\to1.664$ & $1.13\times10^{-4}$ \\
GPTQ W4A8 (seed 43) & 68.27 & 67.43 & 63.93 {\color{blue}($-6.4\%$)} & 1.20 & 41.52/45.51/45.91 & 36.47/40.61/41.01 & 7.86/11.73/12.14 & $0.887\to1.661$ & $1.05\times10^{-4}$ \\
\rowcolor{methodshade}
\quad + Ours (seed 42) & 69.20 & 68.10 & 65.17 {\color{blue}($-5.8\%$)} & 1.18 & 41.56/45.79/46.19 & 36.52/40.80/41.19 & 7.86/11.73/12.14 & $0.899\to1.693$ & $1.08\times10^{-4}$ \\
\midrule
\modelband{10}{\textbf{HY-World 1.5} ($832\times480$, 77 frames, 5 chunks, full-history KV)}
BF16 (seed 42) & 14.18 & 13.16 & 9.45 {\color{blue}($-33.3\%$)} & 8.15 & 27.66/28.65/29.37 & 25.25/27.13/27.88 & 17.50/18.27/18.69 & $0.184\to0.246$ & $1.15\times10^{-3}$ \\
GPTQ W4A8 (seed 42) & 11.78 & 11.12 & 7.41 {\color{blue}($-37.1\%$)} & 10.39 & 21.24/21.26/21.94 & 21.24/21.26/21.59 & 17.50/18.27/18.69 & $0.153\to0.192$ & $1.29\times10^{-3}$ \\
GPTQ W4A8 (seed 43) & 12.02 & 11.44 & 7.67 {\color{blue}($-36.2\%$)} & 10.04 & 21.24/21.26/21.94 & 21.24/21.26/21.59 & 17.50/18.27/18.69 & $0.156\to0.199$ & $1.17\times10^{-3}$ \\
\rowcolor{methodshade}
\quad + Ours (seed 42) & 12.13 & \NA & 7.45 {\color{blue}($-38.6\%$)} & 10.34 & 21.24/21.57/22.29 & 21.24/21.26/21.59 & \NA & $0.157\to0.194$ & \NA \\
\midrule
\modelband{10}{\textbf{Matrix-Game 2.0} ($640\times352$, 81 frames, full-history KV)}
BF16 (seed 42) & 8.15 & 7.40 & 6.23 {\color{blue}($-23.5\%$)} & 13.00 & 15.02/15.87/16.28 & 11.64/12.23/12.63 & 3.54/4.26/5.24 & $0.101\to0.154$ & $7.45\times10^{-5}$ \\
GPTQ W4A8 (seed 42) & 7.16 & 6.48 & 5.29 {\color{blue}($-26.1\%$)} & 15.30 & 12.89/13.61/14.02 & 9.51/10.42/10.82 & 3.54/4.26/5.24 & $0.088\to0.131$ & $7.64\times10^{-5}$ \\
GPTQ W4A8 (seed 43) & 7.15 & 6.54 & 5.32 {\color{blue}($-25.5\%$)} & 15.21 & 12.89/13.61/14.02 & 9.51/10.42/10.82 & 3.54/4.26/5.24 & $0.088\to0.131$ & $7.77\times10^{-5}$ \\
\rowcolor{methodshade}
\quad + Ours (seed 42) & 7.20 & \NA & 5.38 {\color{blue}($-25.3\%$)} & 15.07 & 12.90/13.62/14.03 & 9.52/10.43/10.82 & \NA & $0.089\to0.133$ & \NA \\
\bottomrule
\end{tabular*}
\par\smallskip
\begin{minipage}{\textwidth}
\scriptsize
Percentages and source frame rates (generated frames divided by clip latency, including final decoder drain) use unrounded medians; `+ Ours' denotes GPTQ W4A8 with \method{}, and \NA{} marks unrun sync-control or auxiliary worker/RMSE diagnostics where GPTQ already verified identical decoder residency. Memory triples (GiB) report process-lifetime peak PyTorch allocated, PyTorch reserved, and 10\,ms-sampled NVML process memory across initialization, warmup, and measured runs (excluding untimed validation); for HY-World 1.5 GPTQ / + Ours, generation allocated peak is 20.43 / 20.46\,GiB on 1 GPU (Table~\ref{tab:inference-efficiency}) and 18.03 / 18.05\,GiB on the Async Gen.\ GPU, whereas 21.24\,GiB reflects one-time quantization initialization. For LingBot-World 2.0 14B BF16, both 2-GPU modes run out of memory on the generator GPU during initial full-KV allocation (43.88/46.53/46.93\,GiB partial peak). Per-GPU peaks are non-simultaneous. Denoised latent trajectories are bit-exact to 1-GPU Opt.\ in all evaluated split runs; Pixel RMSE compares normalized $[0,1]$ decoded videos.
\end{minipage}
\end{table*}

\subsection{Single- and Dual-GPU Optimization}
\label{app:system-optimization}
\paragraph{Single-GPU peripheral and VAE optimizations.}
Table~\ref{tab:inference-efficiency} incorporates training-free single-GPU runtime optimizations across all four models (retained inside the four-GPU 14B runtime). On HY-World 1.5, retaining an immutable pinned CPU copy of T5 weights ($\sim\!10.58$\,GiB host memory, initialized outside clip timing) with asynchronous host-to-device copies~\cite{moens2024pinmem} removes a redundant post-encoding GPU-to-CPU weight copy-back (cutting 1-GPU GPTQ latency from $17.90$\,s to $11.95$\,s with bit-exact outputs, while eager BF16 blocks avoid an upstream 19-minute cold Dynamo compile), and removing a redundant single-GPU distributed gather while enabling \texttt{channels\_last\_3d} \texttt{Conv3d} weights~\cite{pytorchconv3dmemory} with decoder-scoped cuDNN benchmarking reduces VAE decode time by $8.3\%$--$11.0\%$ ($5.97\,\text{s}\to5.48\,\text{s}$ on GPTQ). On Matrix-Game 2.0, host-side KV cache indexing, skipping the unused final-chunk KV refresh, \texttt{channels\_last\_3d} decoder weights, and raising the decoder-scoped Dynamo \texttt{cache\_size\_limit} from 8 to 64~\cite{pytorch2024dynamocache} reduce VAE decode time by $18.0\%$--$18.6\%$ ($2.48\,\text{s}\to2.03\,\text{s}$ on GPTQ). On LingBot-World 2.0 (1.3B and 14B), T5 stays on CPU with per-request prompt-cache clearing, and skipping BF16's unused 25th final cache refresh aligns KV update counts with the quantized runtime (zero latent/pixel RMSE on 1.3B), whereas \texttt{channels\_last\_3d} regressed causal VAE decoding ($8.08/8.64\,\text{s}\to10.34\,\text{s}$) and remained disabled. These settings define \emph{1-GPU Opt.}\ in Table~\ref{tab:system-optimization}.

\paragraph{Dual-GPU asynchronous stateful VAE decoding.}
Because causal VAE decoding depends only on completed chunk latents and its internal temporal convolution cache, placing the stateful decoder on a second RTX 5880 Ada overlaps chunk decoding with clean-latent KV refresh and subsequent DiT denoising on the generator GPU (up to two chunks queued via pinned host staging, with final decoder drain included in clip latency; host staging avoids PCIe peer-to-peer corruption observed on the test host). On LingBot-World 2.0, our runtime streams each chunk latent immediately after its fourth flow-to-$x_0$ step instead of deferring \texttt{Wan2\_1\_VAE.decode} until all five chunks complete. Comparing \emph{1-GPU Opt.}, a matched \emph{2-GPU Sync} control, and \emph{2-GPU Async} in Table~\ref{tab:system-optimization}:
\begin{itemize}
 \item \textbf{LingBot-World 2.0 1.3B and 14B.} On 1.3B (seed 42), 2-GPU Async lowers latency to $22.20$\,s ($-16.4\%$, $3.47$\,fps) in BF16, $20.24$\,s ($-18.4\%$, $3.81$\,fps; $20.43$\,s on seed 43) in GPTQ W4A8, and $20.37$\,s ($-19.5\%$, $3.78$\,fps; $+0.65\%$ over GPTQ) with \method{}, cutting generator-GPU peak allocated memory by $\sim\!7.0$\,GiB. On 14B, BF16 still runs out of memory on the generator GPU during full-KV allocation, whereas quantized 2-GPU Async lowers latency from $68.55$\,s to $64.06$\,s ($-6.6\%$, $1.20$\,fps; $63.93$\,s on seed 43) for GPTQ and from $69.20$\,s to $65.17$\,s ($-5.8\%$, $1.18$\,fps; $+1.73\%$ over GPTQ) with \method{}, reducing generator-GPU peak allocated memory to $36.47$--$36.52$\,GiB.
 \item \textbf{HY-World 1.5 and Matrix-Game 2.0.} On seed 42, 2-GPU Async lowers HY-World 1.5 latency to $9.45$\,s ($-33.3\%$, $8.15$\,fps) in BF16, $7.41$\,s ($-37.1\%$, $10.39$\,fps; $7.67$\,s on seed 43) in GPTQ W4A8, and $7.45$\,s ($-38.6\%$, $10.34$\,fps; $+0.54\%$ over GPTQ) with \method{}, and lowers Matrix-Game 2.0 latency to $6.23$\,s ($-23.5\%$, $13.00$\,fps) in BF16, $5.29$\,s ($-26.1\%$, $15.30$\,fps; $5.32$\,s on seed 43) in GPTQ W4A8, and $5.38$\,s ($-25.3\%$, $15.07$\,fps; $+1.54\%$ over GPTQ) with \method{}, widening W4A8 + \method{} latency savings over matched 2-GPU BF16 to $21.2\%$ and $13.7\%$.
\end{itemize}

\begin{table*}[!t]
\centering
\caption{\textbf{Four-GPU context and spatial parallel scaling on LingBot-World 2.0 ($4\times$ RTX 5880 Ada, 48\,GiB per GPU).} All runs generate 77 frames ($832\times480$, 5 chunks, 4 steps) with full-history BF16 KV caching under five warmups and five measured clips (warm allocator, excluding model loading and MP4 export). Blue parentheses show latency reductions from 1-GPU Opt.\ to 4-GPU CP4.}
\label{tab:lingbot-4gpu-scaling}
\scriptsize
\setlength{\tabcolsep}{2.2pt}
\renewcommand{\arraystretch}{1.15}
\begin{tabular*}{\textwidth}{@{\extracolsep{\fill}}lcccccccc@{}}
\toprule
Configuration & \shortstack{1-GPU\\Opt.\ (s)$\downarrow$} & \shortstack{2-GPU\\Async (s)$\downarrow$} & \shortstack{4-GPU\\CP4 (s)$\downarrow$} & \shortstack{4-GPU\\FPS$\uparrow$} & \shortstack{Speedup vs.\\1 / 2 GPU$\uparrow$} & \shortstack{Rank-0 Peak\\Alloc/Res/Proc} & \shortstack{Ranks 1--3 Max\\Alloc/Res/Proc} & \shortstack{GPU$\cdot$s/frame\\1$\to$2$\to$4 GPU} \\
\midrule
\modelband{9}{\textbf{LingBot-World 2.0 1.3B} ($832\times480$, 77 frames, 5 chunks, 4-way DiT CP + halo-8 width VAE + async GPU T5)}
BF16 (seed 42) & 26.56 & 22.20 & 9.11 {\color{blue}($-65.7\%$)} & 8.46 & $2.92\times$ / $2.44\times$ & 16.95/18.13/18.71 & 6.94/8.03/8.60 & $0.345\to0.577\to0.473$ \\
GPTQ W4A8 (seed 42) & 24.79 & 20.24 & 8.88 {\color{blue}($-64.2\%$)} & 8.68 & $2.79\times$ / $2.28\times$ & 14.61/15.99/16.56 & 4.60/5.79/6.36 & $0.322\to0.526\to0.461$ \\
GPTQ W4A8 (seed 43) & 24.89 & 20.43 & 8.92 {\color{blue}($-64.2\%$)} & 8.63 & $2.79\times$ / $2.29\times$ & 14.61/15.99/16.56 & 4.60/5.79/6.36 & $0.323\to0.531\to0.464$ \\
\rowcolor{methodshade}
\quad + Ours (seed 42) & 25.30 & 20.37 & 8.97 {\color{blue}($-64.5\%$)} & 8.58 & $2.82\times$ / $2.27\times$ & 14.62/16.00/16.57 & 4.61/5.84/6.41 & $0.329\to0.529\to0.466$ \\
\midrule
\modelband{9}{\textbf{LingBot-World 2.0 14B} ($832\times480$, 77 frames, 5 chunks, 4-way DiT CP + halo-8 width VAE; CPU T5 on BF16 and CPU-T5 rows, async GPU T5 otherwise)}
BF16 (seed 42) & OOM & OOM & 32.42 & 2.38 & \NA{} / \NA{} & 43.09/44.29/44.86 & 43.09/44.29/44.86 & \NA{}\,$\to$\,\NA{}\,$\to$\,$1.684$ \\
GPTQ W4A8 (seed 42) & 68.55 & 64.06 & 22.25 {\color{blue}($-67.5\%$)} & 3.46 & $3.08\times$ / $2.88\times$ & 28.22/30.70/31.27 & 17.63/19.82/20.39 & $0.890\to1.664\to1.156$ \\
GPTQ W4A8 (seed 43) & 68.27 & 63.93 & 22.21 {\color{blue}($-67.5\%$)} & 3.47 & $3.07\times$ / $2.88\times$ & 28.22/30.70/31.27 & 17.63/19.82/20.39 & $0.887\to1.661\to1.154$ \\
\rowcolor{methodshade}
\quad + Ours (seed 42) & 69.20 & 65.17 & 22.47 {\color{blue}($-67.5\%$)} & 3.43 & $3.08\times$ / $2.90\times$ & 28.27/30.75/31.32 & 17.68/19.81/20.38 & $0.899\to1.693\to1.167$ \\
GPTQ W4A8, CPU T5 (seed 42) & 68.55 & 64.06 & 26.47 {\color{blue}($-61.4\%$)} & 2.91 & $2.59\times$ / $2.42\times$ & 17.63/19.82/20.39 & 17.63/19.82/20.39 & $0.890\to1.664\to1.375$ \\
\rowcolor{methodshade}
\quad + Ours, CPU T5 (seed 42) & 69.20 & 65.17 & 26.89 {\color{blue}($-61.1\%$)} & 2.86 & $2.57\times$ / $2.42\times$ & 17.68/19.79/20.36 & 17.68/19.79/20.36 & $0.899\to1.693\to1.397$ \\
\bottomrule
\end{tabular*}
\par\smallskip
\begin{minipage}{\textwidth}
\scriptsize
Synchronized wall time ends with the assembled $[3,77,480,832]$ GPU video on rank 0; `+ Ours' denotes GPTQ W4A8 with rank-32 \method{} active on all four ranks. Speedups, percentages, and FPS use unrounded medians. Memory triples (GiB) report peak PyTorch allocated, PyTorch reserved, and 10\,ms-sampled NVML process memory (excluding untimed diagnostics); Rank 0 additionally hosts overlapped GPU UMT5-XXL except on 14B BF16, where T5 stays on CPU to fit within 48\,GiB/GPU, and on the 14B CPU-T5 control rows, which match the BF16 T5 placement (as in Table~\ref{tab:inference-efficiency}). Standalone four-way halo-8 VAE reconstruction is near-exact ($\text{RMSE}\le4.31\times10^{-5}$), whereas end-to-end CP4 rollouts exhibit expected floating-point reduction-order drift relative to 1-GPU generation (Sec.~\ref{app:four-gpu-scaling}).
\end{minipage}
\end{table*}

\paragraph{Resource tradeoffs and fidelity.}
Dual-GPU decoding reduces single-stream clip latency at the cost of higher total device-time per frame ($\text{GPU}\cdot\text{s}/\text{frame}$ rises by $61.0\%$--$67.1\%$ on LingBot-World 2.0 1.3B, $86.9\%$--$88.3\%$ on LingBot-World 2.0 14B, $22.9\%$--$33.4\%$ on HY-World 1.5, and $47.8\%$--$52.9\%$ on Matrix-Game 2.0) and leaves first-chunk latency nearly unchanged ($2.15\,\text{s}\to2.10\,\text{s}$ on HY-World 1.5 GPTQ) because overlap hides chunks $1$--$4$ behind subsequent denoising. Relative to \emph{2-GPU Sync} under identical placement, \emph{2-GPU Async} cuts latency by $12.1\%$--$14.9\%$ on LingBot-World 2.0 1.3B, $4.3\%$--$5.2\%$ on LingBot-World 2.0 14B, $28.2\%$--$33.4\%$ on HY-World 1.5, and $15.8\%$--$18.6\%$ on Matrix-Game 2.0. Denoised latent trajectories remain bit-exact to 1-GPU Opt., with decoded $[0,1]$ video $\text{RMSE}\le1.13\times10^{-4}$ across LingBot-World 2.0, $\le1.29\times10^{-3}$ on HY-World 1.5, and $\le7.77\times10^{-5}$ on Matrix-Game 2.0.

\subsection{Four-GPU Context and Spatial Parallelism on LingBot-World 2.0}
\label{app:four-gpu-scaling}
\paragraph{Why dual-GPU decoder offload saturates on LingBot-World 2.0.}
While 2-GPU asynchronous VAE decoding delivers large latency reductions on HY-World 1.5 ($-38.6\%$) and Matrix-Game 2.0 ($-25.3\%$), its gains on LingBot-World 2.0 are bounded ($-19.5\%$ on 1.3B and $-5.8\%$ on 14B), and 14B BF16 still exceeds 48\,GiB on the generator GPU because its full-history KV cache alone occupies $23.80$\,GiB across 40 attention heads. Two bottlenecks account for this behavior: on 14B, five-chunk W4A8 DiT denoising ($\sim\!52.9$\,s) exceeds causal VAE decoding ($\sim\!8.85$\,s) by roughly $6\!:\!1$; on 1.3B, sequential 77-frame causal \texttt{VAE.encode} ($4.87$\,s) and CPU UMT5-XXL ($1.79$\,s) leave $6.66$\,s ($27.1\%$) of non-overlapped front-end latency alongside final-chunk decode drain.

\paragraph{Unified four-GPU parallel runtime.}
To parallelize all stages without repartitioning quantized checkpoints, we combine three mechanisms across four RTX 5880 Ada GPUs (\emph{4-GPU CP4}, Table~\ref{tab:lingbot-4gpu-scaling}):
(i)~\emph{Ulysses context parallelism (CP4) for DiT}, which shards the 6,240 visual tokens per chunk evenly across four ranks and exchanges Q/K/V via a single fused \texttt{all\_to\_all} collective, with 3 heads per rank for the 1.3B model and 10 for the 14B model (sharding the 14B full-history BF16 KV cache to $5.95$\,GiB/rank without history eviction, while token-wise Humming W4A8 linears and rank-32 \method{} K/V branches execute locally on unchanged weights across all 1,200/240 denoising/refresh calls per rank on 1.3B and 1,600/320 on 14B);
(ii)~\emph{four-way width-parallel causal 3D VAE} with an 8-latent-column spatial halo, persistent per-shard temporal convolution caches, and retained global middle-attention layers (cutting standalone encode from $4.77$\,s to $2.18$\,s and decode from $8.26$\,s to $3.54$\,s, whereas narrowing the halo to 4 columns degraded boundary $\text{RMSE}$ to $1.70\times10^{-3}$); and
(iii)~\emph{overlapped GPU text encoding}, running UMT5-XXL on a dedicated rank-0 stream concurrently with \texttt{VAE.encode} ($0.06$\,s exposed wall time) for all 1.3B variants and quantized 14B variants (enabled by KV-sharding memory headroom), while 14B BF16 retains CPU T5 ($4.49$\,s) to stay within 48\,GiB/GPU. Preliminary seed-42 GPTQ screens confirmed that this unified four-GPU layout outperforms dedicated-decoder $3\!+\!1$ (CP3 + 1 VAE GPU) and $2\!+\!2$ (CP2 + 2 VAE GPUs) topologies on both 1.3B and 14B.

\paragraph{Scaling efficiency, 14B W4A8 vs.\ BF16 comparison, and numerical drift.}
Under the identical five-warmup, five-measured protocol (Table~\ref{tab:lingbot-4gpu-scaling}), 4-GPU CP4 reduces GPTQ + \method{} clip latency to $8.97$\,s ($8.58$\,fps; $2.82\times$ vs.\ 1-GPU, $2.27\times$ vs.\ 2-GPU) on 1.3B and $22.47$\,s ($3.43$\,fps; $3.08\times$ vs.\ 1-GPU, $2.90\times$ vs.\ 2-GPU) on 14B, adding only $+1.05\%$ ($+0.09$\,s) and $+0.97\%$ ($+0.22$\,s) latency and $\le\!0.05$\,GiB per-GPU allocated memory over GPTQ ($8.88$\,s and $22.25$\,s). Crucially, sharding the KV cache resolves the 1-/2-GPU BF16 out-of-memory failure on 14B ($32.42$\,s, $2.38$\,fps, $43.09$\,GiB/GPU), providing a direct end-to-end 14B baseline. With T5 on CPU for all variants (as in Table~\ref{tab:inference-efficiency}), GPTQ + \method{} lowers latency by $17.0\%$ ($26.89$\,s; $1.21\times$ speedup), reduces $\text{GPU}\cdot\text{s}/\text{frame}$ by $17.0\%$ ($1.684\to1.397$), and cuts maximum per-GPU allocated memory by $59.0\%$ ($17.68$ vs.\ $43.09$\,GiB), adding $1.58\%$ latency and $0.05$\,GiB over GPTQ ($26.47$\,s). The freed memory further allows overlapped GPU T5 on rank 0, which removes $4.42$\,s of CPU text encoding and reaches $22.47$\,s ($30.7\%$ below BF16; three-run CUDA-event DiT occupancy drops from $21.40$\,s to $16.14$\,s, including $3.95$\,s and $3.49$\,s of communication) at $28.27$\,GiB rank-0 peak. Even on 1.3B, 4-GPU CP4 lowers $\text{GPU}\cdot\text{s}/\text{frame}$ relative to 2-GPU Async ($0.529\to0.466$ with \method{}) by eliminating dedicated-decoder idle stalls. Unlike 2-GPU Async, distributed attention and haloed width convolutions change floating-point reduction order: standalone four-way halo-8 VAE reconstruction remains near-exact across all eight cases ($\text{RMSE}\le4.31\times10^{-5}$; boundary $\text{RMSE}\le7.23\times10^{-5}$), while five-chunk autoregressive CP4 rollouts exhibit expected floating-point trajectory divergence relative to 1-GPU generation (latent $\text{RMSE}$ $0.069$--$0.089$ and $[0,1]$ video $\text{RMSE}$ $0.025$--$0.031$ on 1.3B; latent $\text{RMSE}$ $0.116$--$0.132$ and video $\text{RMSE}$ $0.051$--$0.056$ on quantized 14B, with zero cross-rank divergence on 14B BF16) without seam or corruption artifacts.

\section{Limitations}
\label{app:limitations}
\method{} refines an existing quantized model through low-rank K/V corrections, so its effectiveness depends on the base quantizer preserving useful generative structure. Severe degradation throughout the backbone can exceed the capacity of this local correction. Better base quantizers remain complementary to calibration.

Causal attention sensitivity is a local diagonal approximation evaluated on calibration trajectories. Future work could model cross-channel interactions and perturbation propagation through longer rollouts.

\section{Extended Qualitative Comparisons}
\label{app:qualitative}
\begin{figure*}[!tp]
\centering
\includegraphics[width=\textwidth,height=.92\textheight,keepaspectratio]{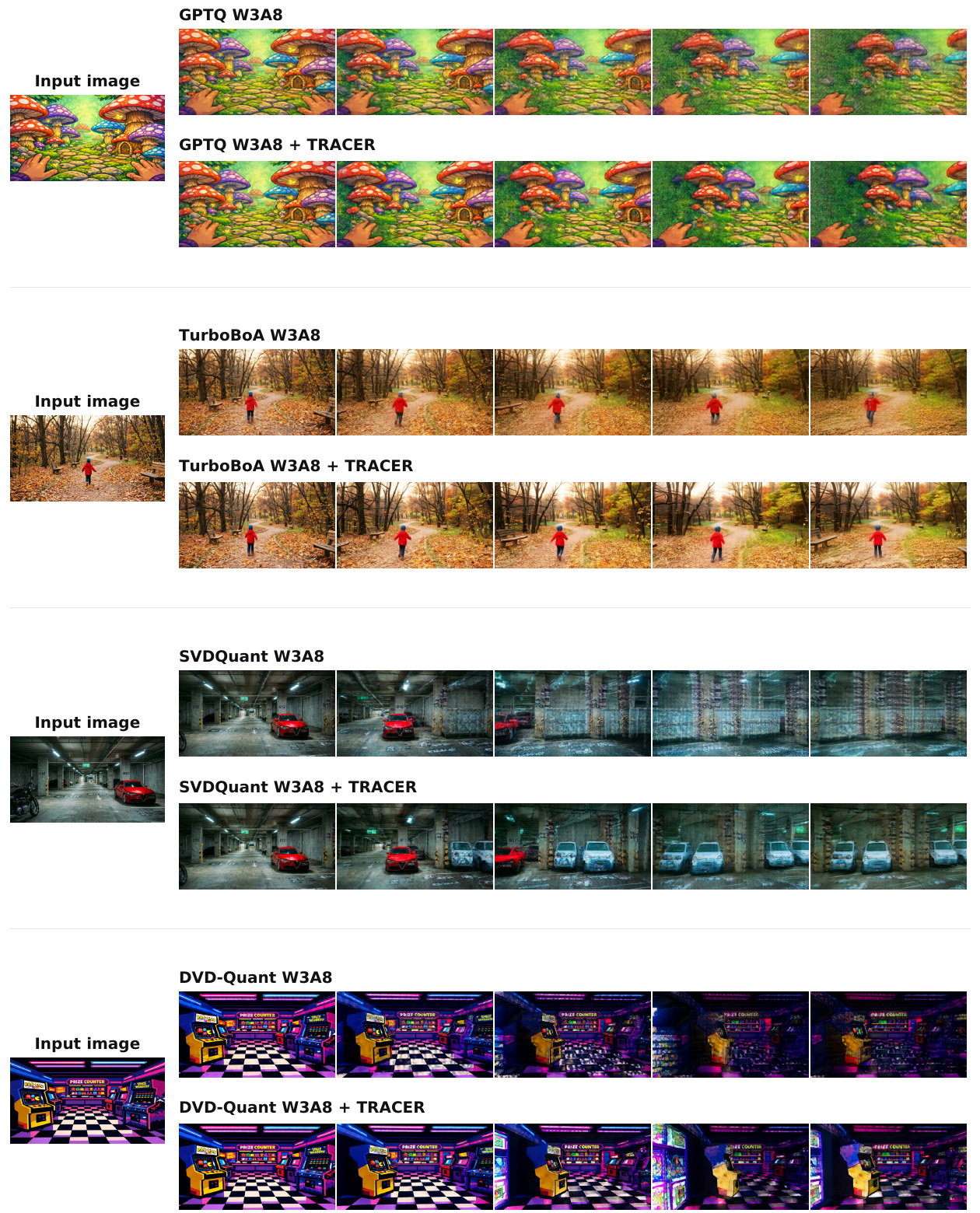}
\caption{\textbf{Qualitative comparisons on HY-World 1.5 (W3A8).} Baseline (top) and + \method{} (bottom) use matching frames.}
\label{fig:qual-hyworld-w3a8}
\end{figure*}

\begin{figure*}[!tp]
\centering
\includegraphics[width=\textwidth,height=.92\textheight,keepaspectratio]{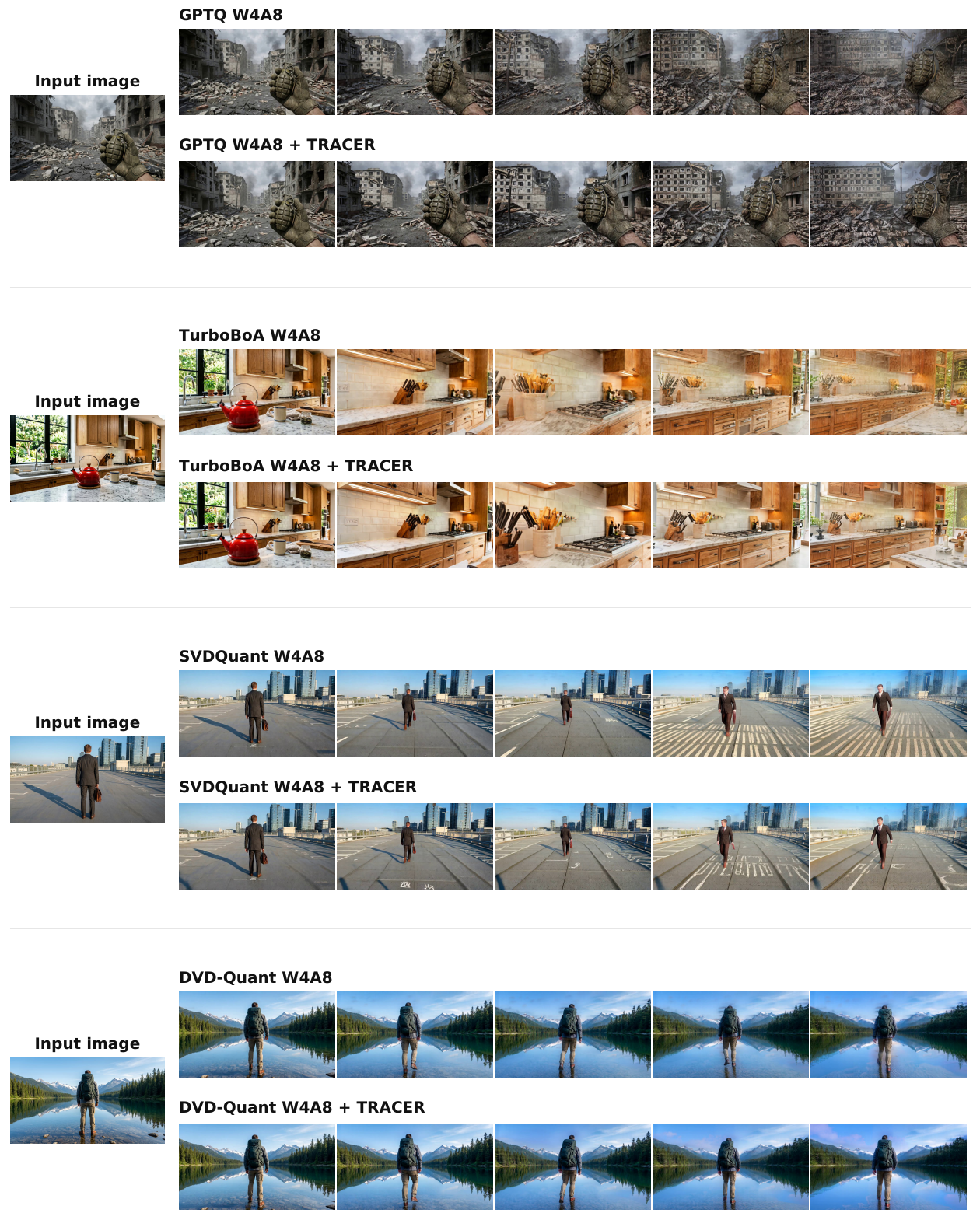}
\caption{\textbf{Qualitative comparisons on HY-World 1.5 (W4A8).} Baseline (top) and + \method{} (bottom) use matching frames.}
\label{fig:qual-hyworld-w4a8}
\end{figure*}

\begin{figure*}[!tp]
\centering
\includegraphics[width=\textwidth,height=.92\textheight,keepaspectratio]{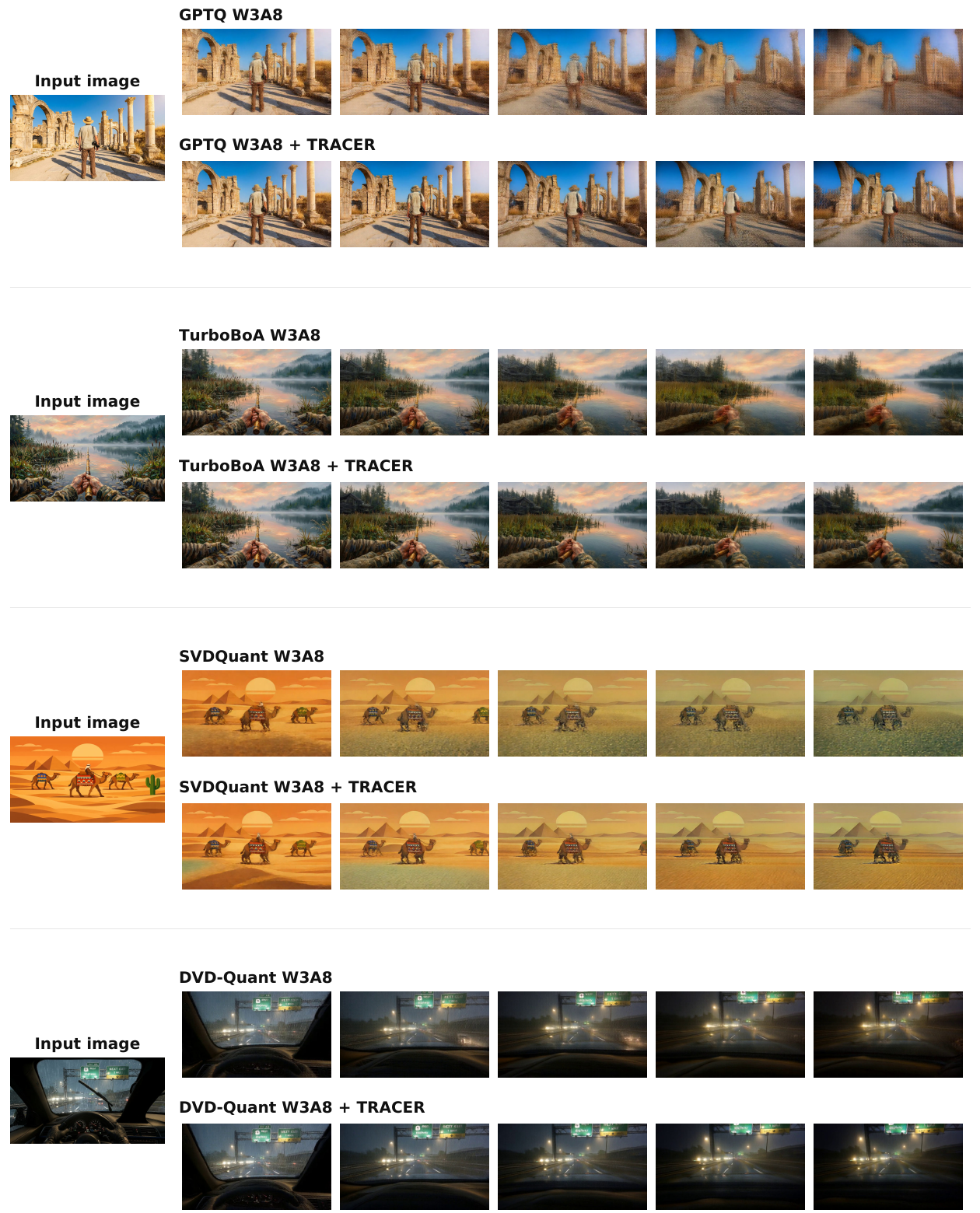}
\caption{\textbf{Qualitative comparisons on LingBot-World 2.0 1.3B (W3A8).} Baseline (top) and + \method{} (bottom) use matching frames.}
\label{fig:qual-lingbot13b-w3a8}
\end{figure*}

\begin{figure*}[!tp]
\centering
\includegraphics[width=\textwidth,height=.92\textheight,keepaspectratio]{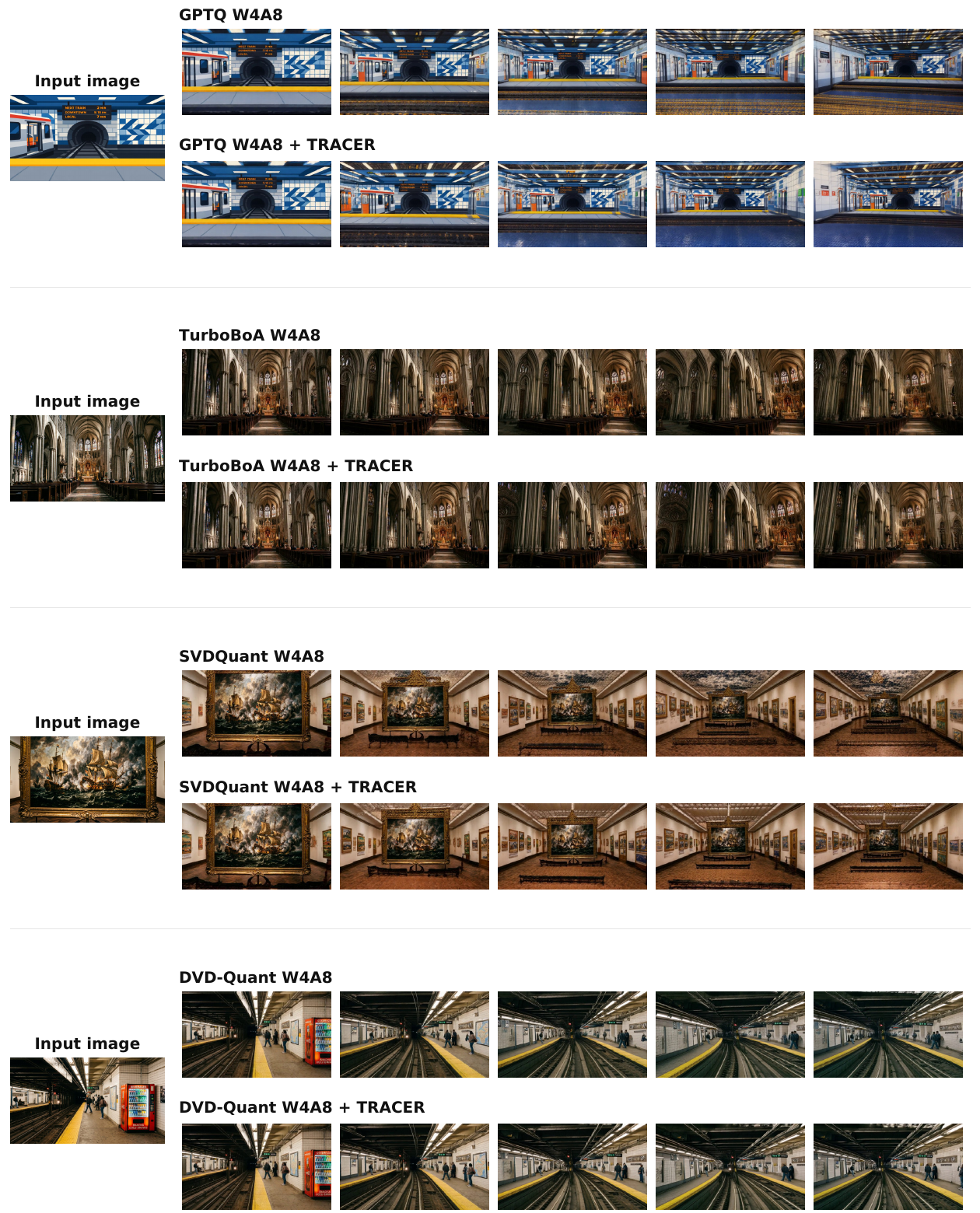}
\caption{\textbf{Qualitative comparisons on LingBot-World 2.0 1.3B (W4A8).} Baseline (top) and + \method{} (bottom) use matching frames.}
\label{fig:qual-lingbot13b-w4a8}
\end{figure*}

\begin{figure*}[!tp]
\centering
\includegraphics[width=\textwidth,height=.92\textheight,keepaspectratio]{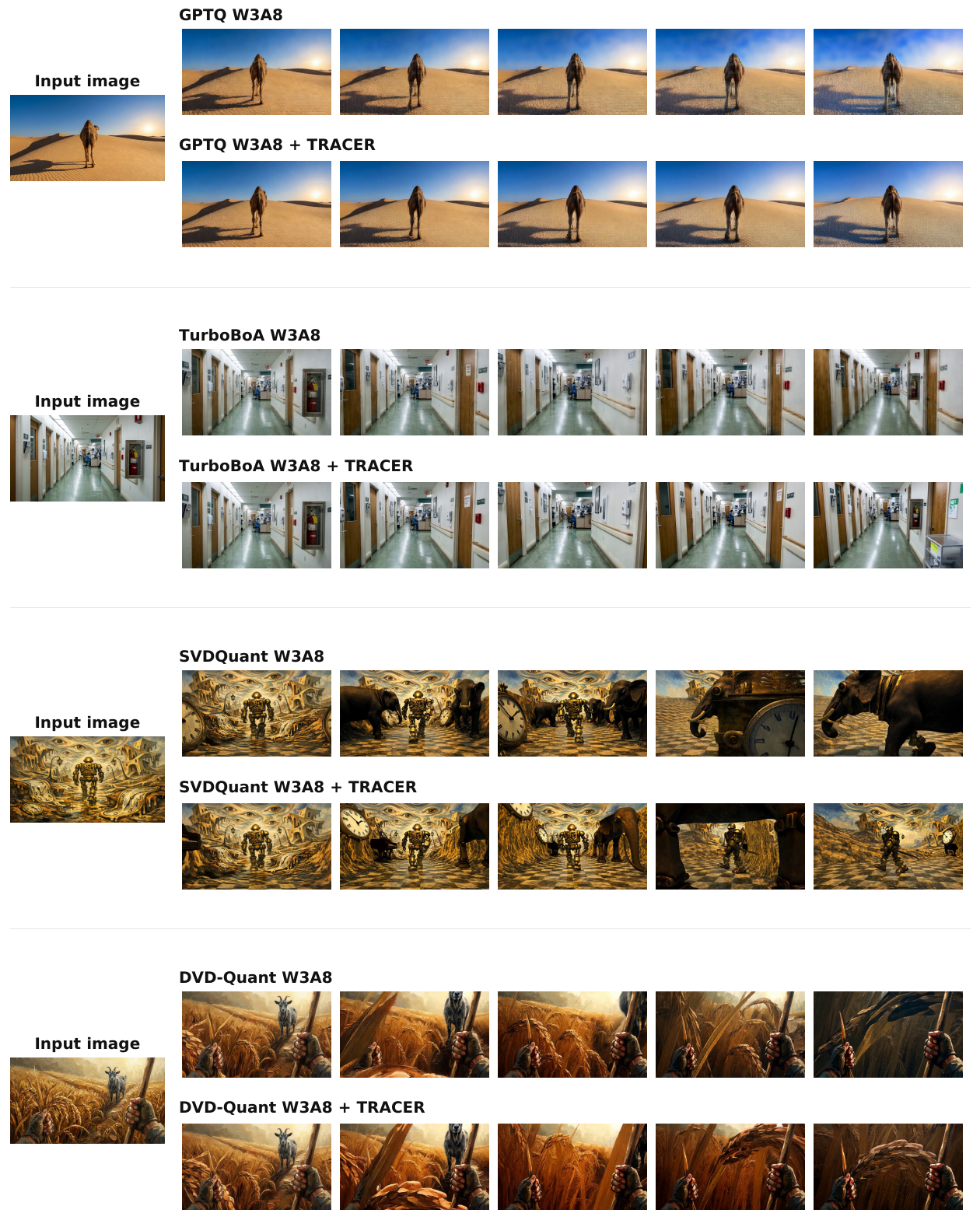}
\caption{\textbf{Qualitative comparisons on LingBot-World 2.0 14B (W3A8).} Baseline (top) and + \method{} (bottom) use matching frames.}
\label{fig:qual-lingbot14b-w3a8}
\end{figure*}

\begin{figure*}[!tp]
\centering
\includegraphics[width=\textwidth,height=.92\textheight,keepaspectratio]{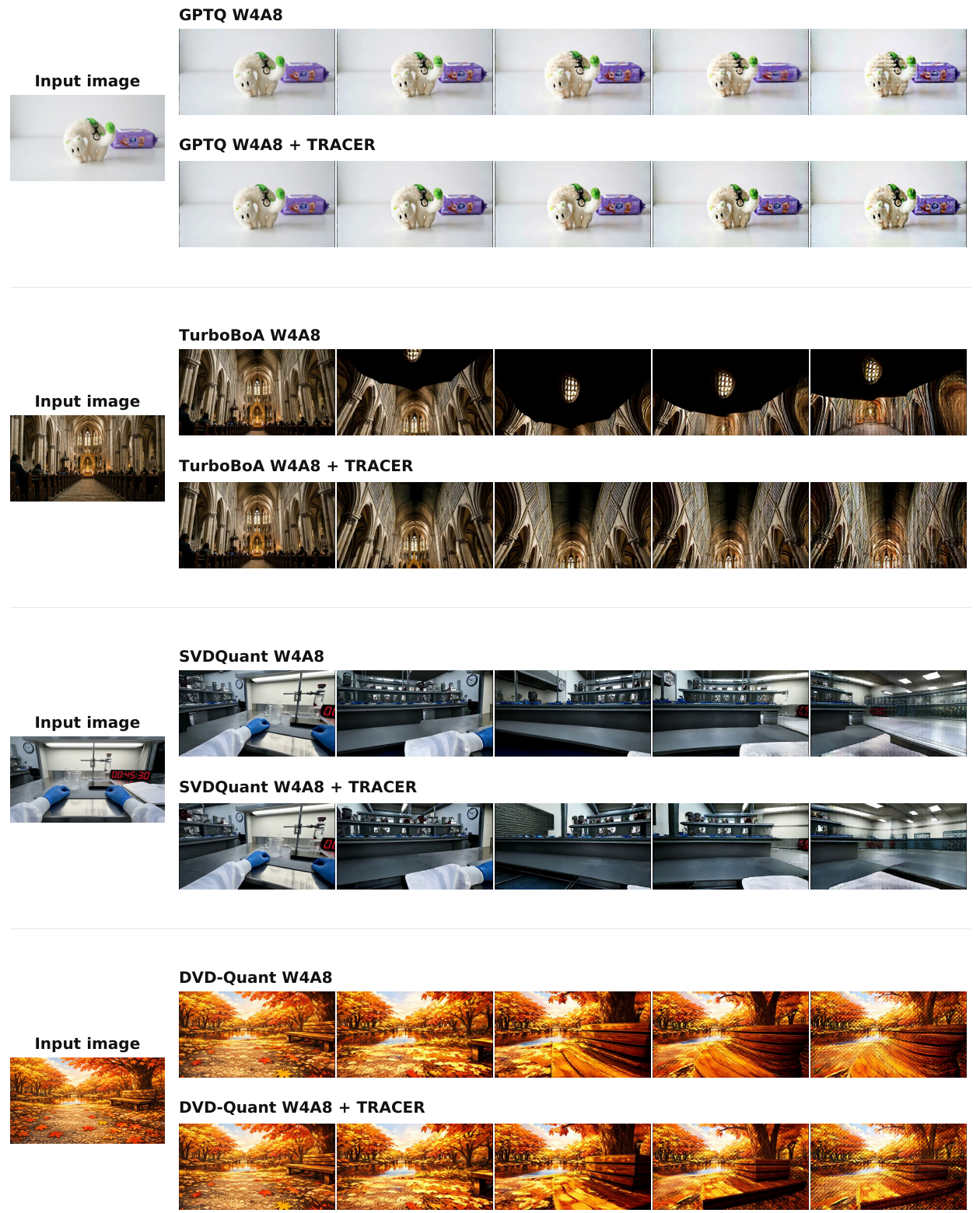}
\caption{\textbf{Qualitative comparisons on Matrix-Game 2.0 (W4A8).} Baseline (top) and + \method{} (bottom) use matching frames.}
\label{fig:qual-matrix-w4a8}
\end{figure*}

Figures~\ref{fig:qual-hyworld-w3a8}--\ref{fig:qual-matrix-w4a8} compare four base quantizers with and without \method{} across models and precisions. Each group shows the input image at left, baseline outputs above, and corrected outputs below. The five columns follow generation order and use identical frame indices within each pair.

\end{document}